\pdfoutput=1
\documentclass[10pt,twocolumn,letterpaper]{article}

\usepackage[pagenumbers]{cvpr}

\usepackage{cuted}

\usepackage{currfile}

\usepackage{caption}

\newcommand{\method}{PRISM-V\xspace}

\DeclareMathOperator*{\argmin}{arg\,min}

\newcommand{\aurocop}{\Psi_{\mathrm{AUROC}}}
\newcommand{\madop}{\Psi_{\mathrm{MAD}}}

\usepackage{multirow}

\definecolor{cvprblue}{rgb}{0.21,0.49,0.74}
\usepackage[pagebackref,breaklinks,colorlinks,allcolors=cvprblue]{hyperref}

\AtBeginDocument{%
  \crefname{appendix}{Sec.}{Secs.}\Crefname{appendix}{Section}{Sections}%
  \crefname{subappendix}{Sec.}{Secs.}\Crefname{subappendix}{Section}{Sections}%
}

\title{Polysemanticity Persists Across Layers: Multi-Concept Feature Descriptions for Vision Models}

\author{Koray Tekin$^{1}$ \qquad Oliver Eberle$^{1,2}$ \qquad Laura Kopf$^{1,2}$\vspace{5pt}\\
$^1$Technische Universit\"at Berlin, Germany\\
$^2$Berlin Institute for the Foundations of Learning and Data (BIFOLD), Berlin, Germany\\
{\tt\small koray.tekin@campus.tu-berlin.de \quad oliver.eberle@tu-berlin.de \quad kopf@tu-berlin.de}
}

\begin{document}
\maketitle
\begin{strip}
\centering
\includegraphics[width=\linewidth]{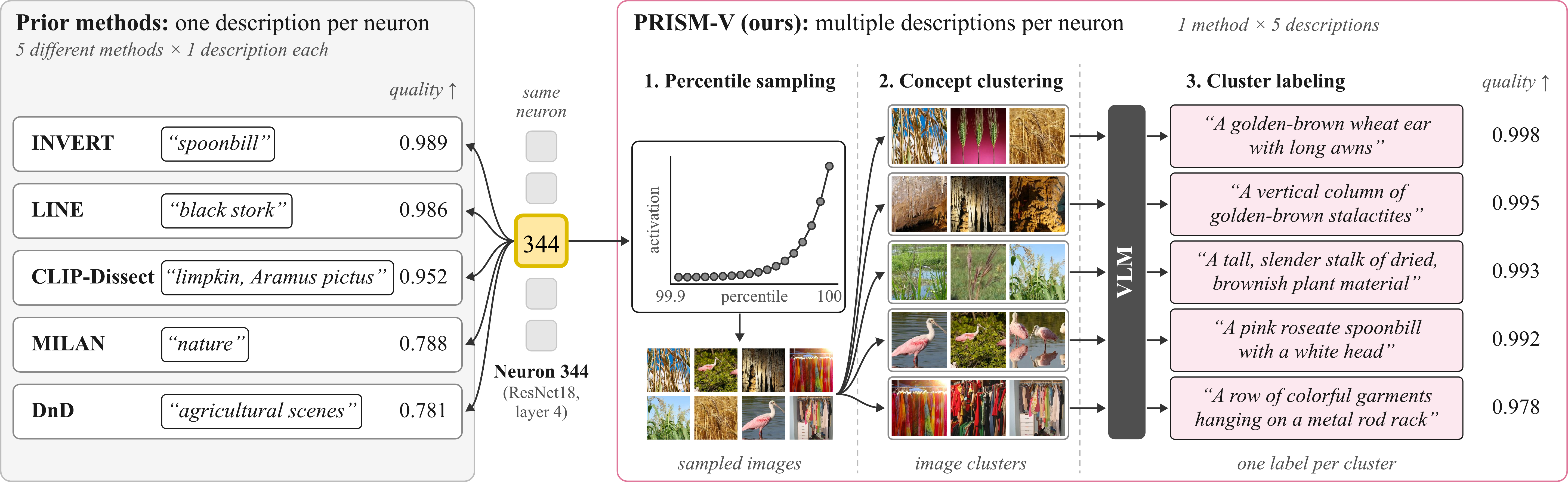}
\captionsetup{hypcap=false}
\captionof{figure}{\textbf{A single description cannot capture a polysemantic neuron.} A neuron is \emph{polysemantic} if it responds to several unrelated concepts, as neuron 344 (ResNet18, layer~4) does for wheat, stalactites, dried stalks, spoonbills and garments. \emph{Left:} prior feature description methods assume one concept per neuron and return a single description, which captures at most one of these concepts (a wading bird) or none (a generic scene). \emph{Right:} \method drops this assumption: it separates the neuron's top activating images into concept clusters and describes each one, giving a description per concept rather than per neuron. Higher quality ($\uparrow$) means a better description.
}
\captionsetup{hypcap=true}
\label{fig:pipeline}%
\end{strip}

\begin{abstract}
Automated interpretability methods use natural-language descriptions to characterize the concepts encoded by neural network features.
However, methods for vision models typically assign a single description to each neuron, without accounting for neuron polysemanticity, which refers to neurons encoding multiple, potentially unrelated concepts.
Existing single-description approaches therefore can provide an incomplete account of polysemantic neurons.
We introduce \method, an unsupervised, architecture- and layer-agnostic framework that describes each neuron of a vision
model by several scored concepts.
\method groups a neuron's most strongly activating images into concept clusters in the embedding space of a
self-supervised encoder, describes each concept cluster with a vision-language model, and scores each description by how strongly images synthesized from it activate the neuron relative to natural images; the dissimilarity of a neuron's descriptions and the number of distinct concepts whose descriptions pass this score measure its polysemanticity.
Across ResNet18, a Places365 ResNet50, and ViT-B/16, the best description
per neuron outperforms five single-label methods on all evaluated layers.
We further characterize how description quality and polysemanticity evolve with depth and find that polysemanticity persists across layers, with approximately four distinct concepts per neuron on average after filtering unsupported and near-duplicate descriptions.
Beyond reliable single neuron descriptions, \method enables the analysis of neuron interactions across layers, revealing how upstream neurons can contribute to the organization and disentanglement of concepts within vision models.

\end{abstract}

\section{Introduction}
\label{sec:intro}

Understanding what the individual neurons of a vision model represent is a central goal of
interpretability: neuron-level explanations reveal which visual concepts a network has learned and
at which depth they emerge~\cite{olah2017feature,bau2017network}, and they help audit and edit it,
\eg, by removing neurons that detect spurious cues~\cite{hernandez2022milan}.
Since a layer contains hundreds to thousands of neurons, such explanations are usually generated
automatically.
Neuron description methods have progressed from scoring neurons against a fixed set of
annotated concepts~\cite{bau2017network} to generating descriptions with a captioning model trained
on human annotations~\cite{hernandez2022milan}, matching activation patterns to concepts through
image-text similarity~\cite{oikarinen2023clipdissect,radford2021clip}, searching for compositional
concept labels whose images a neuron separates best from others~\cite{bykov2023invert}, describing
highly activating images with multimodal generative models~\cite{bai2025dnd}, and iteratively
refining a label with language and text-to-image models guided by activation
feedback~\cite{zaigrajew2026line}.
All of these methods by default return a single description per neuron.

A single description suffices only if the neuron encodes a single concept.
Neurons, however, frequently respond to several unrelated concepts, a phenomenon known as
polysemanticity and commonly attributed to networks representing more features than they have
neurons (superposition)~\cite{olah2020zoom,elhage2022toy,scherlis2022polysemanticity}.
Vision models are no exception: an InceptionV1 neuron responds to both cat faces and car
fronts~\cite{olah2020zoom}, and many CLIP neurons are polysemantic as well~\cite{goh2021multimodal}.
Sparse autoencoders decompose activations into a larger dictionary of sparser, more interpretable
directions~\cite{lim2025patchsae,stevens2025sparse}, but their features can still mix correlated
concepts~\cite{chanin2025hedging}, and the model's own neurons remain polysemantic.
For a polysemantic neuron, a single label must either commit to one facet or fall back to a generic
term: in \cref{fig:pipeline}, INVERT~\cite{bykov2023invert}, LINE~\cite{zaigrajew2026line} and CLIP-Dissect~\cite{oikarinen2023clipdissect} name a wading bird, MILAN~\cite{hernandez2022milan} and
Describe-and-Dissect (DnD)~\cite{bai2025dnd} name nature and agricultural scenes, and none mentions the stalactites or
garments that also activate the neuron. An audit based on such a label overlooks these concepts, and
removing the neuron as a bird detector would remove them as well.

Describing a polysemantic neuron requires separating its concepts, describing each, and verifying
that each description captures what drives the neuron. Building on PRISM~\cite{kopf2025prism}, which
does so for features of language models, we introduce \method for vision neurons: it is
unsupervised, uses pretrained models without fine-tuning and needs no concept vocabulary
(\cref{fig:pipeline}). It groups a neuron's most strongly activating images by what they show, describes each group with a vision-language model at
the granularity and framing that a text-to-image model can reproduce, and scores each description by
how strongly images synthesized from it activate the neuron~\cite{kopf2024cosy}. A neuron's
polysemanticity is then measured by how dissimilar its descriptions are and by the number of
distinct concepts whose descriptions pass this score.

Our contributions are:
\begin{itemize}[leftmargin=*,nosep,topsep=2pt]
\item \method goes beyond single descriptions and describes the multiple concepts of polysemantic neurons (\cref{sec:method,sec:exp-qualitative}).
\item \method describes neurons in any layer with high quality scores: its best description per neuron outperforms all compared methods across evaluated layers and is robust to aggregation, sampling and clustering encoder, and the multi-concept perspective yields at least one accurate description per neuron
  (\cref{sec:exp-benchmark,sec:exp-depth,sec:exp-design}).
\item Polysemanticity scoring gives new insight into vision models: neurons keep multiple distinct
  concepts at every depth (\cref{sec:method-eval,sec:exp-depth,sec:exp-concepts}).
\item Visually distinct concepts of a polysemantic neuron co-activate with largely separate upstream
  neurons, and joint sampling with a concept-specific upstream neuron isolates one of them
  (\cref{sec:circuits}).
\end{itemize}

Code and results are available at \url{https://github.com/Koraytkn/prism-v}.

\section{Related work}
\label{sec:related}

\paragraph{Automated neuron description in vision.}
Neuron description methods aim to explain in words what a neuron encodes: they select a label from a concept set~\cite{bau2017network,oikarinen2023clipdissect,bykov2023invert} or
generate one with captioning
and language models~\cite{hernandez2022milan,bai2025dnd,zaigrajew2026line}.
Some explanations go beyond a single concept: compositional explanations~\cite{mu2020compositional}
combine concepts with logical operators, as INVERT also can; clustered compositional
explanations~\cite{larosa2023clustered} explain several activation ranges separately; and linear
explanations~\cite{oikarinen2024linear} model a unit's activation as a weighted sum of concepts.
These methods draw their concepts from a fixed vocabulary.
Among generative methods, DnD~\cite{bai2025dnd} can return several candidate descriptions, all derived from the
captions of the same exemplars, and its authors note that polysemantic neurons remain a
problem; LINE's authors note that for polysemantic neurons it may explore only a
single direction~\cite{zaigrajew2026line}.
\method instead describes each group of a neuron's exemplars in free text.

\paragraph{Polysemanticity and concept discovery.}
A polysemantic neuron responds to multiple unrelated concepts. Several works separate its facets
without describing them in language.
Multifaceted feature visualization~\cite{nguyen2016multifaceted} clusters a neuron's top-activating
images in the network's own feature space and synthesizes one image per cluster.
PURE~\cite{dreyer2024pure} splits a neuron into ``virtual'' neurons, one per circuit, by clustering
the attributions of its top-activating samples to the neurons of the preceding layer.
\method describes and scores each concept and, in an exploratory analysis, relates them to
co-activating upstream neurons (\cref{sec:circuits}).

\paragraph{Evaluating feature descriptions.}
Neuron descriptions have been evaluated by human raters~\cite{bai2025dnd,srinivas2025sand}, by
simulating a neuron's activations from its description~\cite{bills2023language,oikarinen2024linear},
and by measuring how strongly images generated from a description activate the
neuron~\cite{srinivas2025sand,kopf2024cosy}.
Because methods devised their own criteria, comparing them was difficult; CoSy~\cite{kopf2024cosy}
addresses this with an architecture-agnostic, generation-based score against natural control images.

\section{Method}
\label{sec:method}

\method aims to characterize each neuron through one or more scored concept descriptions, capturing both monosemantic and polysemantic neurons. Its steps
(sampling, clustering, labeling and evaluation; \cref{fig:pipeline}) and notation build on
PRISM~\cite{kopf2025prism}.

\subsection{Preliminaries}
\label{sec:method-prelim}

A \emph{neuron} is a channel of a convolutional layer~\cite{kopf2024cosy,bai2025dnd} or, in a vision
transformer (ViT), a hidden dimension of a multilayer perceptron (MLP)
block~\cite{oikarinen2024linear}. Neuron $i$ of layer $\ell$ produces an activation map
$z_{\ell,i}(x) \in \mathbb{R}^{|\mathcal{P}_\ell|}$ over the positions $\mathcal{P}_\ell$ of an
image $x$: the spatial grid of a convolutional neural network (CNN), or the 196 patch tokens of
ViT-B/16 without the class (CLS) token. We reduce the map to a scalar \emph{feature} by global
average pooling (GAP; compared with max pooling in \cref{sec:exp-design}),
\begin{equation}
  f_{\ell,i}(x) = \frac{1}{|\mathcal{P}_\ell|} \sum_{p \in \mathcal{P}_\ell} z_{\ell,i,p}(x).
  \label{eq:feature}
\end{equation}

We describe post-ReLU channels of CNNs and post-GELU neurons of ViT MLP blocks. Both follow an
element-wise nonlinearity, which gives the neurons a privileged basis; ViT-B/16 residual-stream
neurons lack such a basis and are noticeably less interpretable than MLP
neurons~\cite{oikarinen2024linear}. We therefore use a residual-stream neuron, the CLS output of the final layer norm,
only in the benchmark, where the baseline labels fix the layer (\cref{sec:exp-benchmark}).

\subsection{Percentile sampling}
\label{sec:method-sampling}

Describing a neuron only from its most activating images, as generative methods typically
do~\cite{hernandez2022milan,bai2025dnd}, can miss concepts beyond its dominant one. We
therefore sample exemplars across the range of strong activations rather than only at its peak
(comparison with the top 100 images in \cref{sec:exp-design}). We collect each neuron's features
over a probing dataset $\mathcal{X}$,
\begin{equation}
  \mathcal{A}_{\ell,i} = \big\{ f_{\ell,i}(x) \;\big|\; x \in \mathcal{X} \big\},
  \label{eq:activations}
\end{equation}
and keep one image per level of a high-percentile grid (\cref{fig:pipeline}, step~1). With
$\mathrm{perc}_q$ the $q$-th percentile and the grid
$\mathcal{Q} = \{0.99901, 0.99902, \dots, 1\}$, whose 100 levels span the top $0.1\%$, the
exemplar set is
\begin{equation}
  \mathcal{T}_{\ell,i} = \Big\{ \argmin_{x \in \mathcal{X}}
  \big| f_{\ell,i}(x) - \mathrm{perc}_q(\mathcal{A}_{\ell,i}) \big| \;\Big|\; q \in \mathcal{Q} \Big\}.
  \label{eq:sampling}
\end{equation}
Adjacent levels can select the same image, so $|\mathcal{T}_{\ell,i}| \leq 100$.

We probe every subject model, including the Places365 ResNet50, with the full ImageNet-21k (Winter
2021 release, 13.2M images)~\cite{deng2009imagenet}, as clustering needs several highly activating
exemplars per concept. To avoid storing activations or a second
pass over the data, we estimate all percentiles in one streaming pass with the $P^2$ algorithm in
its histogram form~\cite{jain1985p2}, which updates one marker per level, plus one for the running
minimum, with each observation. For each level, we keep the image closest to the current estimate,
which approximates \cref{eq:sampling} in a single pass.

\subsection{Concept clustering}
\label{sec:method-clustering}

To find a neuron's distinct concepts, we cluster its exemplars in the embedding space of a
self-supervised image encoder, the CLS embedding of DINOv2 ViT-L/14~\cite{oquab2024dinov2}. This
space is independent of the subject model and layer (comparison with a language-aligned encoder
in \cref{sec:exp-design}). We $\ell_2$-normalize each embedding, subtract the mean
normalized embedding of 20k ImageNet-21k images, and normalize again, so that distances reflect how
exemplars differ rather than what natural images share. Then $k$-means~\cite{lloyd1982kmeans} with
$k=5$ partitions the embedded exemplars into concept clusters $C_1,\dots,C_k$ with centroids
$\mu_1,\dots,\mu_k$
(\cref{fig:pipeline}, step~2). A fixed $k$ does not
presume $k$ distinct concepts: the clusters of a monosemantic neuron receive similar descriptions,
which lower the polysemanticity score and merge into one concept (\cref{sec:method-eval}).

\subsection{Concept labeling}
\label{sec:method-labelling}

To describe each concept in text, a vision-language model, Qwen3.5-9B~\cite{qwen2026qwen35} with greedy decoding and thinking disabled, labels each cluster
$C_j$ (\cref{fig:pipeline}, step~3) from the images closest to its
centroid $\mu_j$, which depict the cluster's typical content rather than its strongest activations.
It receives the 8 nearest images, or all images of a smaller
cluster, in one prompt and returns one description $D_j$ of what they share.

Since each description is scored by images synthesized from it (\cref{sec:method-eval}) and the
wording of a labeling prompt can substantially change description quality~\cite{lee2023importance},
we write the prompt for a text-to-image model. It asks for the most specific concept shared by as
many images as possible, described as one prototypical instance in the singular with its visible colors,
materials, textures and shapes, so that the synthesized images show one canonical subject rather than
a group or a grid. When the images agree on framing, such as a close-up that fills the frame, a full
object at a distance or a subject within a wider scene, the description states it, so that the
synthesized images match the exemplars' viewpoint. The answer is one noun phrase of 10 to 25 words;
the full prompt is in the supplement and its effect in \cref{sec:exp-design}.

\subsection{Evaluation}
\label{sec:method-eval}

\paragraph{Description score.}
We score each description with CoSy~\cite{kopf2024cosy}, which measures how strongly images
synthesized from the concept description activate the neuron compared with random natural images (overview in
\cref{sec:supp-eval}). Stable
Diffusion 3.5 Large~\cite{esser2024sd3}
generates $m = 30$ images from the prompt ``A realistic photo of $\{D_j\}$'', whose features
$f_{\ell,i}$ form the target activations $A_1 \in \mathbb{R}^m$. The control activations
$A_0 \in \mathbb{R}^n$ come from the full validation split of the subject model's training data. The
non-parametric area under the receiver operating characteristic curve (AUROC) and the parametric
mean activation difference (MAD) compare the two:
\begin{align}
  \aurocop &= \frac{1}{nm} \sum_{a \in A_0} \sum_{b \in A_1}
  \big(\mathbf{1}[a < b] + \tfrac{1}{2}\,\mathbf{1}[a = b]\big),
  \label{eq:auroc} \\
  \madop &= \frac{\frac{1}{m}\sum_{b \in A_1} b - \bar{a}}
  {\sqrt{\frac{1}{n-1}\sum_{a \in A_0} (a - \bar{a})^2}},
  \label{eq:mad}
\end{align}
with $\bar{a}$ the mean control activation. We report per neuron the \emph{best} description, the
one with the highest AUROC, together with its own MAD, and the \emph{mean} over all $k$ descriptions.

\paragraph{Polysemanticity.}
We measure polysemanticity in two ways, both from the cosine similarities of a neuron's descriptions
embedded with the OpenCLIP ViT-L/14 text encoder~\cite{radford2021clip,cherti2023openclip} trained on
LAION-2B~\cite{schuhmann2022laion5b}. The \emph{polysemanticity score} is one minus their
mean pairwise similarity, so that, as for the counts below, higher means more polysemantic. We also
count concepts by merging near-duplicate descriptions and removing unsupported
ones~\cite{hubner2026prismverification}. We merge with average-linkage
clustering~\cite{sokal1958upgma}: groups merge only if their mean pairwise similarity is at least
$\delta = 0.60$, so that, unlike with single linkage, one similar pair cannot chain unrelated
descriptions. The \emph{concept count} $\kappa$ is the number of groups. The \emph{verified concept
count} $\kappa^{+}$ first removes \emph{unsupported} descriptions, those with AUROC $\leq 0.5$, whose
images activate the neuron no more than natural images; unsupported descriptions thus do not count
as concepts. Both counts are at most $k$, whereas the polysemanticity score has no such cap; the threshold grid is in the supplement (\cref{sec:supp-merge}).

\section{Experiments}
\label{sec:exp}

\subsection{Setup}
\label{sec:exp-setup}

\paragraph{Subject models and neurons.}
We describe neurons of ResNet18~\cite{he2016resnet} and ViT-B/16~\cite{dosovitskiy2021vit}, both
trained on ImageNet-1k~\cite{deng2009imagenet}, and of the ResNet50 released with
Places365~\cite{zhou2017places}. The benchmark (\cref{sec:exp-benchmark}) uses the layers for which
CoSy publishes baseline descriptions~\cite{kopf2024cosy}: the layer feeding each classifier (ResNet
\texttt{layer4} with GAP, which equals the average-pooling output, and the CLS token of the final
ViT layer norm, \texttt{encoder.ln}) and the intermediate ResNet18 \texttt{layer1}. The depth
analysis (\cref{sec:exp-depth}) adds ResNet18 \texttt{layer2} and \texttt{layer3} and the MLP
neurons of ViT-B/16 blocks 3, 6, 9 and 11. Each layer contributes 50 random neurons, without
filtering, and all methods are compared on the same neurons.

\paragraph{Baselines.}
We compare with five single-label methods: INVERT~\cite{bykov2023invert}, CLIP-Dissect~\cite{oikarinen2023clipdissect},
MILAN~\cite{hernandez2022milan}, Describe-and-Dissect (DnD)~\cite{bai2025dnd} and
LINE~\cite{zaigrajew2026line}. For the first three,
we use the descriptions CoSy publishes for these layers. For DnD, we run the authors' code on the
probing data CoSy uses for the other baselines, a 50k-image subset of each model's training set, and
keep its top-ranked description. DnD uses GPT-3.5 Turbo, which OpenAI shut down on October 23, 2026~\cite{openai2026gpt35}, only to summarize image
captions~\cite{bai2025dnd}; we replace it with Qwen3.5-9B, the labeler of \method, and keep DnD's
prompts unchanged. Our runs give the published DnD concept for eight of ten neurons
(\cref{sec:supp-baselines}). LINE publishes labels for only 2--8 of our 50 neurons on the three
classifier-feeding layers, so we run the authors' code unmodified with its published settings and
keep the top concept of its final ranking; for \texttt{layer1}, we use its published labels, which
cover all units (\cref{sec:supp-baselines}).

\paragraph{Scoring.}
We render and score all descriptions, including the published ones, in one setup
(\cref{sec:method-eval}), with the ImageNet-1k (50k images) or Places365 (36.5k) validation split
as control. We report mean AUROC with a 95\% bootstrap
confidence interval over neurons and the percentage of positive MAD scores.

\subsection{Comparison with single-label methods}
\label{sec:exp-benchmark}

\begin{table*}[t]
  \caption{\textbf{The best description of \method scores highest on every layer.} Comparison with
  single-label methods on the CoSy benchmark~\cite{kopf2024cosy}, 50 random neurons per layer. AUROC: mean with 95\% confidence interval; MAD: percentage of positive
  MAD scores. \emph{Best}: the description with the highest AUROC per neuron; \emph{mean}: all $k=5$
  descriptions.}
  \label{tab:benchmark}
  \centering
  \small
  \setlength{\tabcolsep}{0pt}
  \begin{tabular*}{\linewidth}{@{\extracolsep{\fill}}lcccccccc@{}}
    \toprule
    & \multicolumn{2}{c}{ResNet18 \texttt{layer1}} & \multicolumn{2}{c}{ResNet18 \texttt{layer4}}
    & \multicolumn{2}{c}{ResNet50-P365 \texttt{layer4}} & \multicolumn{2}{c}{ViT-B/16 CLS} \\
    \cmidrule(lr){2-3} \cmidrule(lr){4-5} \cmidrule(lr){6-7} \cmidrule(l){8-9}
    Method & AUROC $\uparrow$ & MAD (\%) $\uparrow$ & AUROC $\uparrow$ & MAD (\%) $\uparrow$
    & AUROC $\uparrow$ & MAD (\%) $\uparrow$ & AUROC $\uparrow$ & MAD (\%) $\uparrow$ \\
    \midrule
    MILAN~\cite{hernandez2022milan} & 0.55 (0.46--0.63) & 56.00 & 0.60 (0.54--0.67) & 62.00 & 0.62 (0.54--0.69) & 72.00 & 0.55 (0.49--0.61) & 58.00 \\
    DnD~\cite{bai2025dnd} & 0.67 (0.59--0.75) & 70.00 & 0.78 (0.72--0.84) & 80.00 & 0.89 (0.85--0.93) & 96.00 & 0.59 (0.53--0.64) & 70.00 \\
    CLIP-Dissect~\cite{oikarinen2023clipdissect} & 0.70 (0.64--0.76) & 80.00 & 0.94 (0.90--0.97) & 96.00 & 0.96 (0.94--0.97) & \textbf{100.00} & 0.80 (0.74--0.85) & 92.00 \\
    INVERT~\cite{bykov2023invert} & 0.83 (0.79--0.87) & 96.00 & 0.93 (0.90--0.96) & 96.00 & 0.93 (0.88--0.97) & 94.00 & 0.91 (0.86--0.94) & 96.00 \\
    LINE~\cite{zaigrajew2026line} & 0.83 (0.77--0.88) & 90.00 & 0.98 (0.97--0.99) & \textbf{100.00} & 0.93 (0.90--0.96) & 96.00 & 0.93 (0.91--0.96) & \textbf{100.00} \\
    \midrule
    \method (mean) & 0.81 (0.76--0.85) & 86.40 & 0.95 (0.94--0.97) & 98.40 & 0.95 (0.93--0.97) & 97.60 & 0.77 (0.74--0.80) & 85.60 \\
    \method (best) & \textbf{0.98} (0.97--0.99) & \textbf{100.00} & \textbf{0.99} (0.99--1.00) & \textbf{100.00} & \textbf{1.00} (0.99--1.00) & \textbf{100.00} & \textbf{0.96} (0.94--0.97) & \textbf{100.00} \\
    \bottomrule
  \end{tabular*}
\end{table*}

The best description of \method has the highest AUROC on all four layers, reaches 0.9 or more for
191 of the 200 neurons, and its MAD is positive for every neuron (\cref{tab:benchmark}). INVERT and CLIP-Dissect choose descriptions
from vocabularies that contain the training data's class names~\cite{kopf2024cosy}, which suits
neurons that feed the classifier: there, they come within 0.04--0.07 AUROC of \method on the ResNets.
LINE also starts from ImageNet class names and keeps the concept whose generated images activate the
neuron most, close to what CoSy measures; it is the strongest baseline on ResNet18 \texttt{layer4}
and ViT-B/16. At \texttt{layer1}, far from the classifier, the margin over the best baseline grows to
0.15, and LINE falls to the level of INVERT. \method leads the captioning-based MILAN and DnD by at
least 0.10 AUROC on every layer. DnD
scores lowest on hedged descriptions such as ``various caged animals'' (AUROC 0.64 \vs 0.85 for its
other ResNet18 \texttt{layer4} descriptions), as expected when one description must cover several
concepts. Without any selection, the mean over all $k$ descriptions of \method, including unsupported
ones, still lies within 0.03 AUROC of the strongest baseline on the three ResNet layers and above
MILAN and DnD on all four.

\paragraph{Random-label control.}
Selecting the best of $k$ descriptions by the evaluation score also raises the score of unrelated
descriptions. As a control, we give each neuron the $k$
descriptions of another neuron and take the best. Across the four layers, this reaches 0.73--0.79
AUROC, while the mean over the $k$ descriptions stays at chance (0.47--0.50). The best description of
\method exceeds this selection floor by 0.17--0.27 AUROC (\cref{sec:supp-random}). Choosing the
best description on half of its synthesized images and scoring it on the other half lowers its AUROC
by only 0.0004--0.004.

\subsection{Description quality and polysemanticity across depth}
\label{sec:exp-depth}

\begin{figure}[t]
  \centering
  \includegraphics[width=\linewidth]{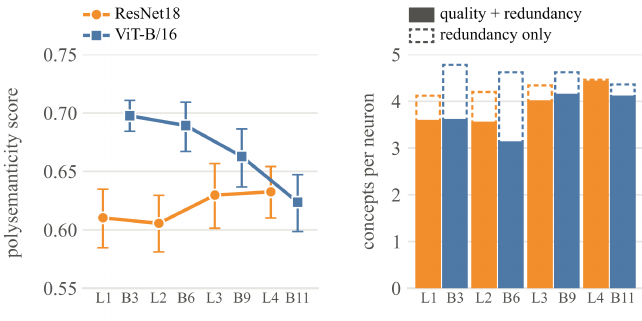}
  \caption{\textbf{Neurons keep multiple distinct concepts at every depth.} Means over 50 random
  neurons per layer for ResNet18 \texttt{layer1}--\texttt{layer4} (L1--L4) and ViT-B/16 MLP blocks 3,
  6, 9 and 11 (B3--B11), paired by relative depth. \emph{Left:} polysemanticity score with 95\%
  bootstrap confidence intervals. \emph{Right:} concepts per neuron (of $k=5$). Filled: unsupported
  descriptions removed (quality), then near-duplicates merged (redundancy; $\kappa^{+}$). Dashed:
  near-duplicates merged only ($\kappa$); the dashed part is the concepts lost to unsupported
  descriptions.}
  \label{fig:depth}
\end{figure}

\paragraph{Description quality.}
On ResNet18, the best description reaches 0.96--0.99 AUROC at every depth (AUROC and MAD per layer
in \cref{sec:supp-depth}), whereas the mean over the
$k$ descriptions rises from 0.81 at \texttt{layer1} to 0.95 at \texttt{layer4}: at shallow layers,
fewer of a neuron's clusters receive a description that drives it. This agrees with previous work, which finds
descriptions of lower layers less accurate for all methods~\cite{kopf2024cosy}, as these layers
respond mostly to colors and textures~\cite{bau2017network}. The MLP neurons of ViT-B/16 reach the
level of ResNet18 at blocks 9 and 11 (best 0.98) but score lower at blocks 3 and 6 (best 0.89 and
0.88, mean 0.68 and 0.63), partly because most neurons there fire so rarely that most levels of the
percentile grid fall on images on which they do not fire: for 35 and 44 of the 50 neurons, at least
80\% of the exemplars lie at the activation floor. Clusters of such images receive descriptions that
do not drive the neuron, and these neurons score 0.10 and 0.17 lower in mean AUROC than the rest of
their block (\cref{sec:supp-depth}). Adapting the percentile window to each neuron's firing rate is a
natural extension for such sparse neurons.
The MLP neurons of block 11 are also better described than the residual-stream CLS unit of
\cref{tab:benchmark} (mean 0.89 \vs 0.77), consistent with their privileged basis
(\cref{sec:method-prelim}) and with Linear Explanations~\cite{oikarinen2024linear}, although the two
also differ in aggregation (patch tokens \vs CLS token).

\paragraph{Polysemanticity.}
Neurons keep multiple distinct concepts at every depth (\cref{fig:depth}). On ResNet18, the polysemanticity score barely
changes (0.61--0.63) and $\kappa$ stays between 4.1 and 4.5, while $\kappa^{+}$ is lowest at
\texttt{layer1} and \texttt{layer2} (3.6 and 3.5) and highest at \texttt{layer4} (4.4), as deeper
descriptions are more often supported. On
ViT-B/16, descriptions become more similar with depth (score from 0.70 to 0.62, $\kappa$ from 4.8 to
4.4). Unsupported descriptions remove the most concepts where description quality is lowest:
$\kappa-\kappa^{+}$ is 1.5 and 1.2 at ViT blocks 6 and 3 and 0.5--0.7 at ResNet18 \texttt{layer1}
and \texttt{layer2}, but only 0.04 at \texttt{layer4} and 0.26 at block 11. Linear Explanations also
use the most concepts per explanation at the last ResNet layer~\cite{oikarinen2024linear}.

\subsection{How many distinct concepts per neuron?}
\label{sec:exp-concepts}

Across all ten evaluated layers, those of \cref{fig:depth} together with ResNet50-P365 and the
ViT-B/16 CLS unit, neurons keep 3.1--4.4 verified concepts on average ($\kappa^{+}$, 3.9 over
layers; 4.4 on ResNet50-P365 and 4.2 on the CLS unit). Of all 500 neurons, 97\% keep at least two
verified concepts and 70\% at least four. The fixed $k$ does not impose these counts: the five
descriptions of ViT-B/16 block-11 neuron 1408 all name waterbirds on rippling water and merge into a
single concept, with a polysemanticity score of 0.30 against 0.62 for its block. A description of one
concept thus leaves most of a neuron's verified concepts undescribed.

Merging removes 4 (ViT-B/16 CLS) to 44 (ResNet18 \texttt{layer1}) of the 250 descriptions per layer.
Scoring each merged concept by the mean AUROC of its descriptions changes the mean AUROC of every
layer by at most 0.005, so merging removes redundant descriptions rather than weak ones. The merge
threshold grid and a manual check of the merged groups are in \cref{sec:supp-merge}.

\subsection{Qualitative results}
\label{sec:exp-qualitative}

\begin{figure*}[t]
  \centering
  \includegraphics[width=\linewidth]{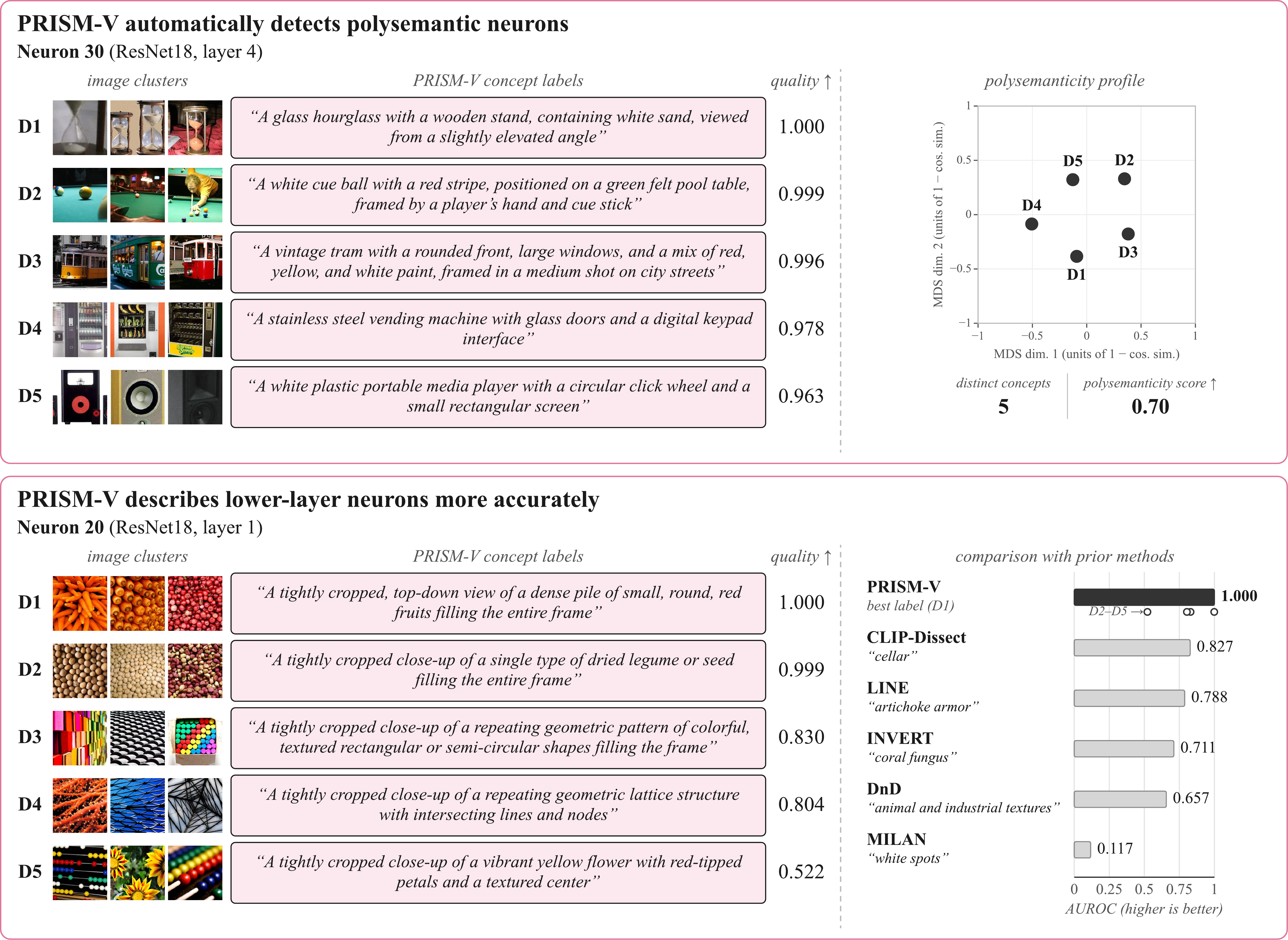}
  \caption{\textbf{\method reveals polysemanticity and describes lower-layer neurons more accurately.} Each row shows three
  images of a concept cluster, its description and its quality (AUROC). \emph{Top:} ResNet18
  \texttt{layer4} neuron 30 has five supported, distinct concepts ($\kappa^{+}=5$) and a
  polysemanticity score of 0.70; \emph{right:} the descriptions placed by multidimensional scaling of
  their pairwise cosine distances. \emph{Bottom:} \texttt{layer1} neuron 20; \emph{right:} AUROC of
  the best description of \method (circles: D2--D5) compared to the single labels of all five baselines.}
  \label{fig:qualitative}
\end{figure*}

\Cref{fig:qualitative} (top) shows ResNet18 \texttt{layer4} neuron 30, whose five clusters show an
hourglass, a cue ball on a pool table, a vintage tram, a vending machine and a portable media player.
All five descriptions are supported (AUROC 0.96--1.00), and they are far apart in the text embedding
space (right): the most similar pair has a cosine similarity of 0.36, below $\delta = 0.60$, so none
merge ($\kappa^{+}=5$), and the polysemanticity score of 0.70 exceeds the layer mean of 0.63. Neuron
30 is typical of its layer, where 46 of the 50 neurons keep four or five verified concepts
(\cref{sec:exp-concepts}).

At \texttt{layer1} in \Cref{fig:qualitative} (bottom), neuron 20 responds to close-ups of densely packed small objects, such as
red fruits and dried legumes (AUROC 1.000 and 0.999), and to repeating geometric patterns
(0.80--0.83). Its best description scores above all baseline labels (0.12--0.83), such as
``cellar'', ``coral fungus'' and ``white spots''. A fifth cluster, a yellow flower, is barely
supported (0.52); such clusters are more frequent at shallow layers (\cref{sec:exp-depth}).

The unfiltered benchmark sample includes neurons that respond to how an image looks rather than
what it shows, which are hard to describe and to score. ResNet18
\texttt{layer4} neuron 163, second lowest of its layer in mean AUROC, responds to blurry,
low-resolution photographs: its descriptions name the depicted content, \eg, a yellow flower (AUROC
0.89), the synthesized images are sharp, and most baselines also score below their layer averages,
\eg, LINE 0.80 (0.98 on average). The exemplars of ResNet50-P365 neuron 1531, lowest of its layer,
all show printed lettering; descriptions centered on it, such as a shop sign, score 0.94--0.99, and
those centered on a food can or a battery pack 0.36--0.39 (\cref{sec:supp-hard}).

\subsection{Design choices}
\label{sec:exp-design}

\begin{table}[t]
  \caption{\textbf{The best description is robust to aggregation, sampling and encoder.} Each row
  replaces one choice of \method (GAP, percentile sampling, DINOv2, descriptive prompt) on the 50
  ResNet18 \texttt{layer4} neurons of \cref{tab:benchmark} and keeps the rest fixed. Means over
  neurons of the best and mean description score, of the polysemanticity score (PS) and of
  $\kappa^{+}$ ($\kappa$ in \cref{sec:supp-ablations}). The GMP row is sampled and scored with GMP.
  Polysemanticity of the concise labels (3 words on average) is not comparable.}
  \label{tab:ablations}
  \centering
  \small
  \setlength{\tabcolsep}{0pt}
  \begin{tabular*}{\linewidth}{@{\extracolsep{\fill}}lcccccc@{}}
    \toprule
    & \multicolumn{2}{c}{AUROC} & \multicolumn{2}{c}{MAD} & & \\
    \cmidrule(lr){2-3} \cmidrule(lr){4-5}
    Variant & best & mean & best & mean & PS & $\kappa^{+}$ \\
    \midrule
    \method & 0.994 & 0.954 & 5.73 & 3.99 & 0.633 & 4.42 \\
    \midrule
    GMP & 0.993 & 0.938 & 5.47 & 3.42 & 0.643 & 4.46 \\
    Exact top-100 & 0.997 & 0.967 & 6.87 & 4.78 & 0.609 & 4.10 \\
    OpenCLIP & 0.993 & 0.940 & 5.79 & 3.82 & 0.657 & 4.64 \\
    Concise prompt & 0.985 & 0.896 & 5.15 & 3.23 & -- & -- \\
    \bottomrule
  \end{tabular*}
\end{table}

\Cref{tab:ablations} shows changes of one choice at a time on the 50 ResNet18 \texttt{layer4} benchmark
neurons. Aggregation, sampling and encoder leave the best description at 0.993--0.997 AUROC; the
concise labeling prompt lowers it. The choices differ instead in the mean scores, MAD and concepts found.

\paragraph{Aggregation and sampling.}
Each aggregation selects and scores images with its own signal (\cref{sec:method-prelim}). Global
max pooling (GMP) is close to GAP in AUROC but lowers the mean MAD (3.42 \vs 3.99); we keep GAP, which is also the unit the baselines
describe (\cref{sec:exp-setup}). Exact top-100 sampling, which keeps the 100 most activating images instead of one per
percentile level, scores higher on every quality metric but finds fewer verified concepts ($\kappa^{+}$ 4.10 \vs 4.42): it concentrates on the neuron's dominant concept. For neuron 6, four of the five
top-100 clusters show brass instruments, whereas the percentile grid also finds brass latch hardware
and a gold-plated religious artifact (AUROC 0.98 each). Percentile sampling thus trades some score for coverage of a neuron's
concepts (\cref{sec:method-sampling}).

\paragraph{Clustering encoder.}
The language-aligned OpenCLIP encoder matches DINOv2 in description quality and yields more distinct
descriptions (polysemanticity score +0.025, $\kappa^{+}$ +0.22). Both measures, however, embed descriptions with the
OpenCLIP text encoder, whose space its image clusters share, so part of this gain may stem from the
shared space. We therefore keep DINOv2 (\cref{sec:method-clustering}), which is trained on images
alone and clusters independently of the space in which polysemanticity is measured. The results are
also robust to the encoder version: in an earlier protocol, replacing DINOv2 with
DINOv3~\cite{simeoni2025dinov3} on 80 neurons of ResNet18 and ViT-B/16 changed the mean AUROC by
$-0.001$ (95\% CI [$-0.013$, 0.011]), and the intervals of the other three scores also include zero
(\cref{sec:supp-ablations}).

\paragraph{Labeling prompt.}
The prompt choice affects AUROC most. On a largely separate pool of neurons (\cref{sec:supp-benchmark}), we
developed it iteratively from a concise prompt into the descriptive prompt of \cref{sec:method-labelling}, which adds the visible attributes, a single prototypical
subject and the framing that the synthesized images must reproduce (both prompts in
\cref{sec:supp-ablations}). Concise labels of about three words lower all four quality metrics and the
best description for 40 of 50 neurons. They drop the attribute that drives the neuron, as when neuron
71's ``brightly colored aluminum beverage can with a printed label \dots'' (AUROC 0.99) becomes
``Aluminum beverage cans'' (0.38), or name a texture where the neuron responds to an object, as when
a leather car seat (0.96) becomes ``Textured fabric surfaces'' (0.20). Conversely, in an earlier
protocol, a texture-only prompt at the shallowest layers (ResNet18 stem, ViT-B/16 block 0) improved
clusters that the default prompt describes as objects but broke coherent object clusters, \eg
``police van with blue and orange stripes'' (0.79) became ``diagonal orange and blue stripes''
(0.09), and lowered mean AUROC by 0.24 and 0.14.

\section{Tracing concept interactions across layers}
\label{sec:circuits}

Although many neurons are polysemantic, vision models reliably infer class structure and perform
downstream tasks, raising the question of how this apparent ambiguity is resolved throughout the
network. While neuron-level polysemanticity can decrease in later layers, suggesting increasing
specialization, as observed in ViT-B/16 (\cref{sec:exp-depth}), interactions between neurons may
provide a complementary mechanism for disambiguating concepts through distributed representations.
Prior work has studied interactions between features and their role in contextualizing representations~\cite{eberle2020building,pan2024dissecting}, as well as disentanglement across different levels of neural network representations, from individual neurons~\cite{dreyer2024pure,mahoney2023} to concept subspaces~\cite{chormai2024disentangled} and channels~\cite{hesse2025}.
Here, we use \method to analyze how co-activating neurons
in earlier layers provide contextual information for distinguishing a polysemantic neuron's concepts.

\paragraph{Co-activation.}
We ask whether the concepts of an \emph{anchor} neuron $a = (\ell, i)$ are
associated with separate or with shared neurons $j$ of an earlier layer $\ell' < \ell$, with
features $f_a = f_{\ell,i}$ and $f_j = f_{\ell',j}$.
We illustrate the analysis on
ResNet18 \texttt{layer4} neuron 182, whose five concepts are an airliner, a sailboat, a lattice
tower, a shorebird and a hawk, with the 256 neurons of \texttt{layer3} as upstream neurons; further
anchors are in \cref{sec:supp-circuits}.
For each concept cluster of the anchor and each upstream neuron $j$, we compute AUROC and MAD
(\cref{eq:auroc,eq:mad}) between $f_j$ on the cluster's natural exemplars and on 500
class-balanced ImageNet validation images, and rank the upstream neurons by AUROC\,$\times$\,MAD,
which combines how consistently and how strongly the exemplars activate $j$. Two concepts associated
with the same upstream neurons share many of their 25 highest-ranked neurons, their top-25 sets; by
chance, two such sets share $25^2/256 \approx 2.4$. For neuron 182, the airliner, the shorebird and the hawk form the
three most similar pairs of clusters in the embedding space of \cref{sec:method-clustering} (centroid
cosine 0.15--0.26 \vs 0.05--0.14 for the other pairs) and share 15--18 neurons per pair, whereas all
other pairs share 6--11. Concepts that look alike share more upstream neurons, and visually distinct concepts have largely
separate ones.

\begin{figure}[t]
  \centering
  \includegraphics[width=\linewidth]{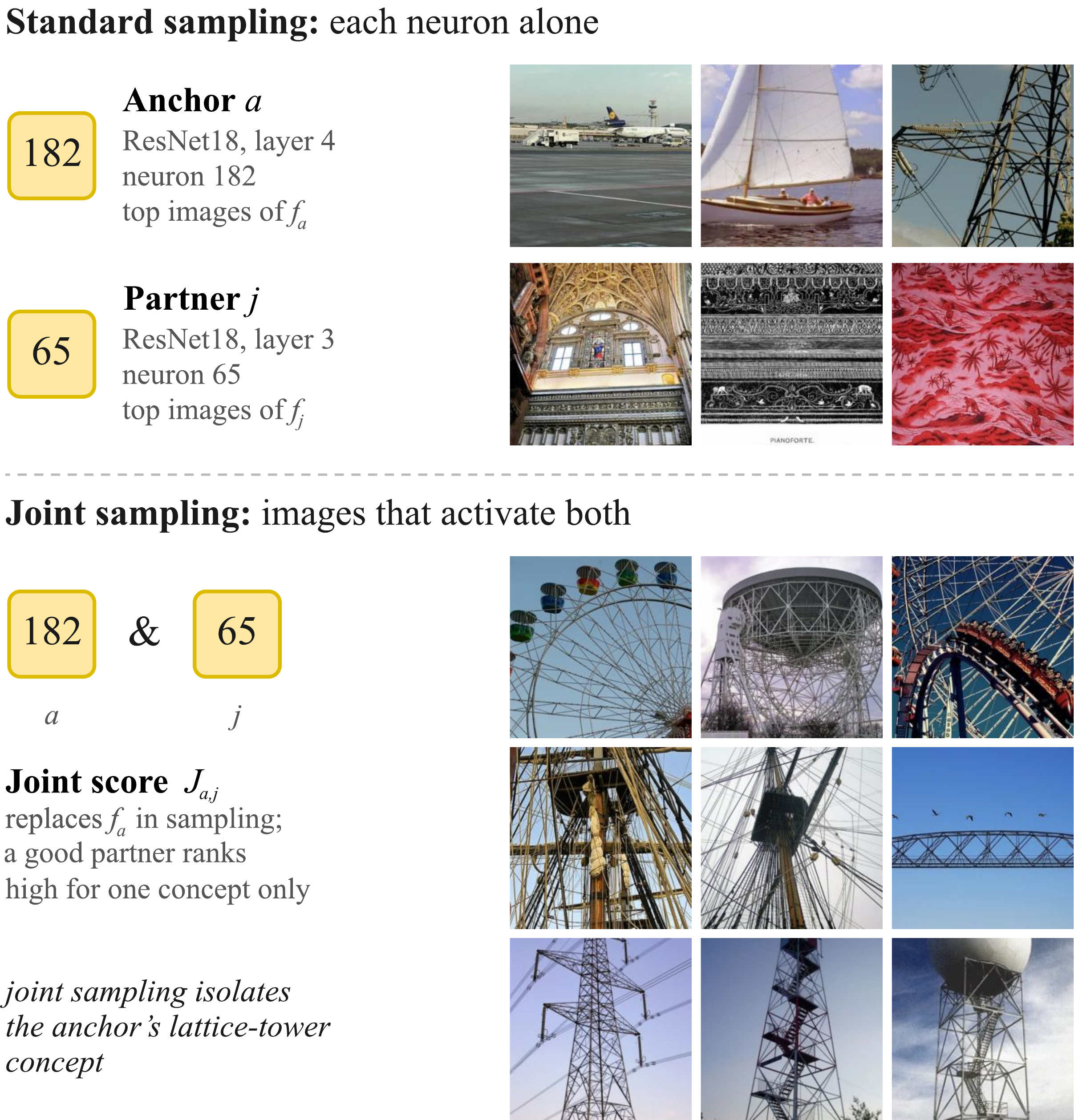}
  \caption{\textbf{Joint sampling isolates one concept.} \emph{Top:} exemplars of the anchor, ResNet18
  \texttt{layer4} neuron 182 (three of its five concepts), and of the partner, \texttt{layer3}
  neuron 65 (ornate, intricately patterned surfaces), each sampled alone. \emph{Bottom:} images sampled by
  $J_{a,j}$ (\cref{eq:joint}), which activate both neurons, show lattice, truss and
  rigging structures, isolating the anchor's lattice-tower concept.}
  \label{fig:circuits}
\vspace{-0.5em}
\end{figure}

\paragraph{Joint sampling.}
To test whether an upstream neuron singles out a concept, we sample images that activate both the
anchor $a$ and a partner $j$. As the two neurons differ in scale, we map each feature to its empirical
CDF $\hat{F}$ over a fixed reference sample of 50k ImageNet-21k images and score each image by
their minimum,
\begin{equation}
  J_{a,j}(x) = \min\big(\hat{F}_a(f_a(x)),\, \hat{F}_j(f_j(x))\big).
  \label{eq:joint}
\end{equation}
$J_{a,j}$ replaces $f_a$ in percentile sampling (\cref{eq:activations,eq:sampling}), and the
exemplars are clustered and described as before (\cref{sec:method-clustering,sec:method-labelling}).
A good partner ranks high for one concept and low for all others. For the
lattice tower, \texttt{layer3} neuron 65 ranks second, and at best 91st for the others. Its
joint clusters show lattice and truss structures against the sky, such as a
transmission tower, a truss bridge and an observation tower (\cref{fig:circuits}): joint sampling
isolates the anchor's lattice-tower concept (all concept sets in \cref{sec:supp-circuits}).

\section{Conclusion}
\label{sec:conclusion}

A single description cannot capture a polysemantic neuron, which responds to multiple unrelated
concepts. \method automatically detects such neurons and reliably describes their associated concepts. With it,
we show that polysemanticity persists across layers: after unsupported and near-duplicate
descriptions are removed, neurons keep about four distinct concepts on average (3.1--4.4 per layer),
most of which a single label leaves undescribed.
The multi-concept view also yields more accurate descriptions: the best description per neuron
outperforms five single-label methods on every evaluated layer and is robust to aggregation,
sampling and clustering encoder.

The concept sets also allow a neuron to be analyzed one concept at a time. In a
cross-layer analysis, visually distinct concepts co-activate with largely separate upstream neurons,
and joint sampling with a concept-specific upstream neuron can isolate a single concept. This
suggests that upstream neurons provide the context that distinguishes a polysemantic neuron's
concepts. Together, our findings highlight the value of multi-concept descriptions and motivate future research into how concepts interact, coordinate across contexts, and ultimately influence network computation.

\paragraph{Limitations.}
Neurons that respond to how an image looks rather than what it shows, such as blur, watermarks or
overlaid text, remain hard to describe and to score (\cref{sec:exp-qualitative}). Such neurons can
reveal that a model relies on spurious correlations, as Clever Hans predictors do~\cite{lapuschkin2019cleverhans},
and detecting them remains open. Moreover, hyperparameters such as $k$, the number of images shown to
the labeler, the percentile grid and $\delta$ are fixed rather than searched exhaustively, as every
setting requires new descriptions and image synthesis; the concept counts are thus capped at $k$ and
depend on $\delta$, and the design choices were tested on one layer.

\section*{LLM Usage Statement}
\label{sec:llm-statement}

\paragraph{In the method.}
\method describes concept clusters with a vision-language model
(Qwen3.5-9B~\cite{qwen2026qwen35}) and scores the descriptions on images synthesized by Stable
Diffusion~3.5~\cite{esser2024sd3} (\cref{sec:method}); the Describe-and-Dissect~\cite{bai2025dnd} and
LINE~\cite{zaigrajew2026line} baselines also use language models.

\paragraph{In the research and writing.}
We used Claude Code with Anthropic's Claude Sonnet and Opus models as an assistant to edit and
refine author-produced work: polishing the text, summarizing and checking related work and
bibliography entries, refining figure code, and helping implement and debug the experiment and
analysis code under the authors' direction. The research questions, method and experimental design
are the authors'. The assistant also helped accelerate the statistical inspection of results and the
decisions based on them, for example when the authors compared alternative formulations of the
co-activation score (\cref{sec:circuits}) or revised the labeling prompt
(\cref{sec:method-labelling}) after inspecting exemplar clusters and their descriptions together
with the assistant. Where the assistant suggested refinements to author-designed components, the
authors evaluated them before adopting them; the prompt variants were tested experimentally
(\cref{sec:exp-design}). The authors verified all code, results, text and citations, including the
supplementary material, and take full responsibility for the content.

{
    \small
    \bibliographystyle{ieeenat_fullname}
    \bibliography{main}

\begin{thebibliography}{48}
\providecommand{\natexlab}[1]{#1}
\providecommand{\url}[1]{\texttt{#1}}
\expandafter\ifx\csname urlstyle\endcsname\relax
  \providecommand{\doi}[1]{doi: #1}\else
  \providecommand{\doi}{doi: \begingroup \urlstyle{rm}\Url}\fi

\bibitem[Bai et~al.(2025)Bai, Iyer, Oikarinen, Kulkarni, and Weng]{bai2025dnd}
Nicholas Bai, Rahul~Ajay Iyer, Tuomas Oikarinen, Akshay~R. Kulkarni, and
  Tsui-Wei Weng.
\newblock Interpreting neurons in deep vision networks with language models.
\newblock \emph{Transactions on Machine Learning Research}, 2025.

\bibitem[Bau et~al.(2017)Bau, Zhou, Khosla, Oliva, and
  Torralba]{bau2017network}
David Bau, Bolei Zhou, Aditya Khosla, Aude Oliva, and Antonio Torralba.
\newblock Network dissection: Quantifying interpretability of deep visual
  representations.
\newblock In \emph{Proceedings of the {IEEE} Conference on Computer Vision and
  Pattern Recognition}, pages 6541--6549, 2017.

\bibitem[Bills et~al.(2023)Bills, Cammarata, Mossing, Tillman, Gao, Goh,
  Sutskever, Leike, Wu, and Saunders]{bills2023language}
Steven Bills, Nick Cammarata, Dan Mossing, Henk Tillman, Leo Gao, Gabriel Goh,
  Ilya Sutskever, Jan Leike, Jeff Wu, and William Saunders.
\newblock Language models can explain neurons in language models.
\newblock
  \url{https://openaipublic.blob.core.windows.net/neuron-explainer/paper/index.html},
  2023.

\bibitem[Bykov et~al.(2023)Bykov, Kopf, Nakajima, Kloft, and
  H{\"o}hne]{bykov2023invert}
Kirill Bykov, Laura Kopf, Shinichi Nakajima, Marius Kloft, and Marina M.-C.
  H{\"o}hne.
\newblock Labeling neural representations with inverse recognition.
\newblock In \emph{Advances in Neural Information Processing Systems}, 2023.

\bibitem[Chanin et~al.(2025)Chanin, Dulka, and
  Garriga-Alonso]{chanin2025hedging}
David Chanin, Tom{\'a}{\v{s}} Dulka, and Adri{\`a} Garriga-Alonso.
\newblock Feature hedging: Correlated features break narrow sparse
  autoencoders.
\newblock \emph{arXiv preprint arXiv:2505.11756}, 2025.

\bibitem[Cherti et~al.(2023)Cherti, Beaumont, Wightman, Wortsman, Ilharco,
  Gordon, Schuhmann, Schmidt, and Jitsev]{cherti2023openclip}
Mehdi Cherti, Romain Beaumont, Ross Wightman, Mitchell Wortsman, Gabriel
  Ilharco, Cade Gordon, Christoph Schuhmann, Ludwig Schmidt, and Jenia Jitsev.
\newblock Reproducible scaling laws for contrastive language-image learning.
\newblock In \emph{Proceedings of the {IEEE/CVF} Conference on Computer Vision
  and Pattern Recognition}, pages 2818--2829, 2023.

\bibitem[Chormai et~al.(2024)Chormai, Herrmann, M{\"u}ller, and
  Montavon]{chormai2024disentangled}
Pattarawat Chormai, Jan Herrmann, Klaus-Robert M{\"u}ller, and Gr{\'e}goire
  Montavon.
\newblock Disentangled explanations of neural network predictions by finding
  relevant subspaces.
\newblock \emph{IEEE Transactions on Pattern Analysis and Machine
  Intelligence}, 46\penalty0 (11):\penalty0 7283--7299, 2024.

\bibitem[Deng et~al.(2009)Deng, Dong, Socher, Li, Li, and
  Fei-Fei]{deng2009imagenet}
Jia Deng, Wei Dong, Richard Socher, Li-Jia Li, Kai Li, and Li Fei-Fei.
\newblock {ImageNet}: A large-scale hierarchical image database.
\newblock In \emph{Proceedings of the {IEEE} Conference on Computer Vision and
  Pattern Recognition}, pages 248--255, 2009.

\bibitem[Dosovitskiy et~al.(2021)Dosovitskiy, Beyer, Kolesnikov, Weissenborn,
  Zhai, Unterthiner, Dehghani, Minderer, Heigold, Gelly, Uszkoreit, and
  Houlsby]{dosovitskiy2021vit}
Alexey Dosovitskiy, Lucas Beyer, Alexander Kolesnikov, Dirk Weissenborn,
  Xiaohua Zhai, Thomas Unterthiner, Mostafa Dehghani, Matthias Minderer, Georg
  Heigold, Sylvain Gelly, Jakob Uszkoreit, and Neil Houlsby.
\newblock An image is worth 16x16 words: Transformers for image recognition at
  scale.
\newblock In \emph{International Conference on Learning Representations}, 2021.

\bibitem[Dreyer et~al.(2024)Dreyer, Purelku, Vielhaben, Samek, and
  Lapuschkin]{dreyer2024pure}
Maximilian Dreyer, Erblina Purelku, Johanna Vielhaben, Wojciech Samek, and
  Sebastian Lapuschkin.
\newblock {PURE}: Turning polysemantic neurons into pure features by
  identifying relevant circuits.
\newblock In \emph{Proceedings of the {IEEE/CVF} Conference on Computer Vision
  and Pattern Recognition Workshops}, 2024.

\bibitem[Eberle et~al.(2020)Eberle, B{\"u}ttner, Kr{\"a}utli, M{\"u}ller,
  Valleriani, and Montavon]{eberle2020building}
Oliver Eberle, Jochen B{\"u}ttner, Florian Kr{\"a}utli, Klaus-Robert
  M{\"u}ller, Matteo Valleriani, and Gr{\'e}goire Montavon.
\newblock Building and interpreting deep similarity models.
\newblock \emph{IEEE Transactions on Pattern Analysis and Machine
  Intelligence}, 44\penalty0 (3):\penalty0 1149--1161, 2020.

\bibitem[Elhage et~al.(2022)Elhage, Hume, Olsson, Schiefer, Henighan, Kravec,
  Hatfield-Dodds, Lasenby, Drain, Chen, Grosse, McCandlish, Kaplan, Amodei,
  Wattenberg, and Olah]{elhage2022toy}
Nelson Elhage, Tristan Hume, Catherine Olsson, Nicholas Schiefer, Tom Henighan,
  Shauna Kravec, Zac Hatfield-Dodds, Robert Lasenby, Dawn Drain, Carol Chen,
  Roger Grosse, Sam McCandlish, Jared Kaplan, Dario Amodei, Martin Wattenberg,
  and Christopher Olah.
\newblock Toy models of superposition.
\newblock Transformer Circuits Thread,
  \url{https://transformer-circuits.pub/2022/toy_model/index.html}, 2022.

\bibitem[Esser et~al.(2024)Esser, Kulal, Blattmann, Entezari, M{\"u}ller,
  Saini, Levi, Lorenz, Sauer, Boesel, Podell, Dockhorn, English, and
  Rombach]{esser2024sd3}
Patrick Esser, Sumith Kulal, Andreas Blattmann, Rahim Entezari, Jonas
  M{\"u}ller, Harry Saini, Yam Levi, Dominik Lorenz, Axel Sauer, Frederic
  Boesel, Dustin Podell, Tim Dockhorn, Zion English, and Robin Rombach.
\newblock Scaling rectified flow transformers for high-resolution image
  synthesis.
\newblock In \emph{International Conference on Machine Learning}, 2024.

\bibitem[Goh et~al.(2021)Goh, Cammarata, Voss, Carter, Petrov, Schubert,
  Radford, and Olah]{goh2021multimodal}
Gabriel Goh, Nick Cammarata, Chelsea Voss, Shan Carter, Michael Petrov, Ludwig
  Schubert, Alec Radford, and Chris Olah.
\newblock Multimodal neurons in artificial neural networks.
\newblock Distill, \url{https://doi.org/10.23915/distill.00030}, 2021.

\bibitem[He et~al.(2016)He, Zhang, Ren, and Sun]{he2016resnet}
Kaiming He, Xiangyu Zhang, Shaoqing Ren, and Jian Sun.
\newblock Deep residual learning for image recognition.
\newblock In \emph{Proceedings of the {IEEE} Conference on Computer Vision and
  Pattern Recognition}, pages 770--778, 2016.

\bibitem[Hernandez et~al.(2022)Hernandez, Schwettmann, Bau, Bagashvili,
  Torralba, and Andreas]{hernandez2022milan}
Evan Hernandez, Sarah Schwettmann, David Bau, Teona Bagashvili, Antonio
  Torralba, and Jacob Andreas.
\newblock Natural language descriptions of deep visual features.
\newblock In \emph{International Conference on Learning Representations}, 2022.

\bibitem[Hesse et~al.(2025)Hesse, Fischer, Schaub-Meyer, and Roth]{hesse2025}
Robin Hesse, Jonas Fischer, Simone Schaub-Meyer, and Stefan Roth.
\newblock Disentangling polysemantic channels in convolutional neural networks.
\newblock In \emph{2025 IEEE/CVF Conference on Computer Vision and Pattern
  Recognition Workshops (CVPRW)}, pages 4799--4803, 2025.

\bibitem[Holm(1979)]{holm1979simple}
Sture Holm.
\newblock A simple sequentially rejective multiple test procedure.
\newblock \emph{Scandinavian Journal of Statistics}, 6\penalty0 (2):\penalty0
  65--70, 1979.

\bibitem[H{\"u}bner(2026)]{hubner2026prismverification}
Eduard H{\"u}bner.
\newblock Improving polysemanticity scoring for large language models.
\newblock GitHub repository, \url{https://github.com/eduardhubner/BA-prism},
  2026.

\bibitem[Jain and Chlamtac(1985)]{jain1985p2}
Raj Jain and Imrich Chlamtac.
\newblock The {$P^2$} algorithm for dynamic calculation of quantiles and
  histograms without storing observations.
\newblock \emph{Communications of the {ACM}}, 28\penalty0 (10):\penalty0
  1076--1085, 1985.

\bibitem[Kopf et~al.(2024)Kopf, Bommer, Hedstr{\"o}m, Lapuschkin, H{\"o}hne,
  and Bykov]{kopf2024cosy}
Laura Kopf, Philine~Lou Bommer, Anna Hedstr{\"o}m, Sebastian Lapuschkin, Marina
  M.-C. H{\"o}hne, and Kirill Bykov.
\newblock {CoSy}: Evaluating textual explanations of neurons.
\newblock In \emph{Advances in Neural Information Processing Systems}, 2024.

\bibitem[Kopf et~al.(2025)Kopf, Feldhus, Bykov, Bommer, Hedstr{\"o}m,
  H{\"o}hne, and Eberle]{kopf2025prism}
Laura Kopf, Nils Feldhus, Kirill Bykov, Philine~Lou Bommer, Anna Hedstr{\"o}m,
  Marina M.-C. H{\"o}hne, and Oliver Eberle.
\newblock Capturing polysemanticity with {PRISM}: A multi-concept feature
  description framework.
\newblock In \emph{Advances in Neural Information Processing Systems}, 2025.

\bibitem[{La Rosa} et~al.(2023){La Rosa}, Gilpin, and
  Capobianco]{larosa2023clustered}
Biagio {La Rosa}, Leilani~H. Gilpin, and Roberto Capobianco.
\newblock Towards a fuller understanding of neurons with clustered
  compositional explanations.
\newblock In \emph{Advances in Neural Information Processing Systems}, 2023.

\bibitem[Lapuschkin et~al.(2019)Lapuschkin, W{\"a}ldchen, Binder, Montavon,
  Samek, and M{\"u}ller]{lapuschkin2019cleverhans}
Sebastian Lapuschkin, Stephan W{\"a}ldchen, Alexander Binder, Gr{\'e}goire
  Montavon, Wojciech Samek, and Klaus-Robert M{\"u}ller.
\newblock Unmasking {Clever Hans} predictors and assessing what machines really
  learn.
\newblock \emph{Nature Communications}, 10:\penalty0 1096, 2019.

\bibitem[Lee et~al.(2023)Lee, Oikarinen, Chatha, Chang, Chen, and
  Weng]{lee2023importance}
Justin Lee, Tuomas Oikarinen, Arjun Chatha, Keng-Chi Chang, Yilan Chen, and
  Tsui-Wei Weng.
\newblock The importance of prompt tuning for automated neuron explanations.
\newblock \emph{arXiv preprint arXiv:2310.06200}, 2023.

\bibitem[Lim et~al.(2025)Lim, Choi, Choo, and Schneider]{lim2025patchsae}
Hyesu Lim, Jinho Choi, Jaegul Choo, and Steffen Schneider.
\newblock Sparse autoencoders reveal selective remapping of visual concepts
  during adaptation.
\newblock In \emph{International Conference on Learning Representations}, 2025.

\bibitem[Lloyd(1982)]{lloyd1982kmeans}
Stuart Lloyd.
\newblock Least squares quantization in {PCM}.
\newblock \emph{IEEE Transactions on Information Theory}, 28\penalty0
  (2):\penalty0 129--137, 1982.

\bibitem[Mu and Andreas(2020)]{mu2020compositional}
Jesse Mu and Jacob Andreas.
\newblock Compositional explanations of neurons.
\newblock In \emph{Advances in Neural Information Processing Systems}, 2020.

\bibitem[Nguyen et~al.(2016)Nguyen, Yosinski, and
  Clune]{nguyen2016multifaceted}
Anh Nguyen, Jason Yosinski, and Jeff Clune.
\newblock Multifaceted feature visualization: Uncovering the different types of
  features learned by each neuron in deep neural networks.
\newblock \emph{arXiv preprint arXiv:1602.03616}, 2016.

\bibitem[Oikarinen and Weng(2023)]{oikarinen2023clipdissect}
Tuomas Oikarinen and Tsui-Wei Weng.
\newblock {CLIP-Dissect}: Automatic description of neuron representations in
  deep vision networks.
\newblock In \emph{International Conference on Learning Representations}, 2023.

\bibitem[Oikarinen and Weng(2024)]{oikarinen2024linear}
Tuomas Oikarinen and Tsui-Wei Weng.
\newblock Linear explanations for individual neurons.
\newblock In \emph{International Conference on Machine Learning}, 2024.

\bibitem[Olah et~al.(2017)Olah, Mordvintsev, and Schubert]{olah2017feature}
Chris Olah, Alexander Mordvintsev, and Ludwig Schubert.
\newblock Feature visualization.
\newblock Distill, \url{https://doi.org/10.23915/distill.00007}, 2017.

\bibitem[Olah et~al.(2020)Olah, Cammarata, Schubert, Goh, Petrov, and
  Carter]{olah2020zoom}
Chris Olah, Nick Cammarata, Ludwig Schubert, Gabriel Goh, Michael Petrov, and
  Shan Carter.
\newblock Zoom in: An introduction to circuits.
\newblock Distill, \url{https://doi.org/10.23915/distill.00024.001}, 2020.

\bibitem[{OpenAI}(2026)]{openai2026gpt35}
{OpenAI}.
\newblock {GPT-3.5 Turbo}.
\newblock \url{https://developers.openai.com/api/docs/models/gpt-3.5-turbo},
  2026.
\newblock Accessed November 17, 2026.

\bibitem[Oquab et~al.(2024)Oquab, Darcet, Moutakanni, Vo, Szafraniec, Khalidov,
  Fernandez, Haziza, Massa, El-Nouby, et~al.]{oquab2024dinov2}
Maxime Oquab, Timoth{\'e}e Darcet, Th{\'e}o Moutakanni, Huy Vo, Marc
  Szafraniec, Vasil Khalidov, Pierre Fernandez, Daniel Haziza, Francisco Massa,
  Alaaeldin El-Nouby, et~al.
\newblock {DINOv2}: Learning robust visual features without supervision.
\newblock \emph{Transactions on Machine Learning Research}, 2024.

\bibitem[O’Mahony et~al.(2023)O’Mahony, Andrearczyk, Müller, and
  Graziani]{mahoney2023}
Laura O’Mahony, Vincent Andrearczyk, Henning Müller, and Mara Graziani.
\newblock Disentangling neuron representations with concept vectors.
\newblock In \emph{2023 IEEE/CVF Conference on Computer Vision and Pattern
  Recognition Workshops (CVPRW)}, pages 3770--3775, 2023.

\bibitem[Pan et~al.(2024)Pan, Philip, Xie, and Schwartz]{pan2024dissecting}
Xu Pan, Aaron Philip, Ziqian Xie, and Odelia Schwartz.
\newblock Dissecting query-key interaction in vision transformers.
\newblock In \emph{The Thirty-eighth Annual Conference on Neural Information
  Processing Systems}, 2024.

\bibitem[{Qwen Team}(2026)]{qwen2026qwen35}
{Qwen Team}.
\newblock {Qwen3.5}: Towards native multimodal agents.
\newblock \url{https://qwen.ai/blog?id=qwen3.5}, 2026.

\bibitem[Radford et~al.(2021)Radford, Kim, Hallacy, Ramesh, Goh, Agarwal,
  Sastry, Askell, Mishkin, Clark, Krueger, and Sutskever]{radford2021clip}
Alec Radford, Jong~Wook Kim, Chris Hallacy, Aditya Ramesh, Gabriel Goh,
  Sandhini Agarwal, Girish Sastry, Amanda Askell, Pamela Mishkin, Jack Clark,
  Gretchen Krueger, and Ilya Sutskever.
\newblock Learning transferable visual models from natural language
  supervision.
\newblock In \emph{International Conference on Machine Learning}, pages
  8748--8763, 2021.

\bibitem[Scherlis et~al.(2022)Scherlis, Sachan, Jermyn, Benton, and
  Shlegeris]{scherlis2022polysemanticity}
Adam Scherlis, Kshitij Sachan, Adam~S. Jermyn, Joe Benton, and Buck Shlegeris.
\newblock Polysemanticity and capacity in neural networks.
\newblock \emph{arXiv preprint arXiv:2210.01892}, 2022.

\bibitem[Schuhmann et~al.(2022)Schuhmann, Beaumont, Vencu, Gordon, Wightman,
  Cherti, Coombes, Katta, Mullis, Wortsman, Schramowski, Kundurthy, Crowson,
  Schmidt, Kaczmarczyk, and Jitsev]{schuhmann2022laion5b}
Christoph Schuhmann, Romain Beaumont, Richard Vencu, Cade Gordon, Ross
  Wightman, Mehdi Cherti, Theo Coombes, Aarush Katta, Clayton Mullis, Mitchell
  Wortsman, Patrick Schramowski, Srivatsa Kundurthy, Katherine Crowson, Ludwig
  Schmidt, Robert Kaczmarczyk, and Jenia Jitsev.
\newblock {LAION-5B}: An open large-scale dataset for training next generation
  image-text models.
\newblock In \emph{Advances in Neural Information Processing Systems Datasets
  and Benchmarks Track}, 2022.

\bibitem[Sim{\'e}oni et~al.(2025)Sim{\'e}oni, Vo, Seitzer,
  et~al.]{simeoni2025dinov3}
Oriane Sim{\'e}oni, Huy~V. Vo, Maximilian Seitzer, et~al.
\newblock {DINOv3}.
\newblock \emph{arXiv preprint arXiv:2508.10104}, 2025.

\bibitem[Sokal and Michener(1958)]{sokal1958upgma}
Robert~R. Sokal and Charles~D. Michener.
\newblock A statistical method for evaluating systematic relationships.
\newblock \emph{University of Kansas Science Bulletin}, 38:\penalty0
  1409--1438, 1958.

\bibitem[Srinivas et~al.(2025)Srinivas, Oikarinen, Srivastava, Weng, and
  Weng]{srinivas2025sand}
Anvita~Agarwal Srinivas, Tuomas Oikarinen, Divyansh Srivastava, Wei-Hung Weng,
  and Tsui-Wei Weng.
\newblock {SAND}: Enhancing open-set neuron descriptions through spatial
  awareness.
\newblock In \emph{Proceedings of the {IEEE/CVF} Winter Conference on
  Applications of Computer Vision}, pages 2993--3002, 2025.

\bibitem[Stevens et~al.(2025)Stevens, Chao, Berger-Wolf, and
  Su]{stevens2025sparse}
Samuel Stevens, Wei-Lun Chao, Tanya Berger-Wolf, and Yu Su.
\newblock Interpretable and testable vision features via sparse autoencoders.
\newblock \emph{arXiv preprint arXiv:2502.06755}, 2025.

\bibitem[Wilcoxon(1945)]{wilcoxon1945individual}
Frank Wilcoxon.
\newblock Individual comparisons by ranking methods.
\newblock \emph{Biometrics Bulletin}, 1\penalty0 (6):\penalty0 80--83, 1945.

\bibitem[Zaigrajew et~al.(2026)Zaigrajew, Piechota, Sekula, Gelar, and
  Biecek]{zaigrajew2026line}
Vladimir Zaigrajew, Micha{\l} Piechota, Gaspar Sekula, Pawe{\l} Gelar, and
  Przemys{\l}aw Biecek.
\newblock {LINE}: {LLM}-based iterative neuron explanations for vision models.
\newblock In \emph{Advances in Neural Information Processing Systems}, 2026.

\bibitem[Zhou et~al.(2018)Zhou, Lapedriza, Khosla, Oliva, and
  Torralba]{zhou2017places}
Bolei Zhou, Agata Lapedriza, Aditya Khosla, Aude Oliva, and Antonio Torralba.
\newblock Places: A 10 million image database for scene recognition.
\newblock \emph{IEEE Transactions on Pattern Analysis and Machine
  Intelligence}, 40\penalty0 (6):\penalty0 1452--1464, 2018.

\end{thebibliography}
}

\clearpage
\maketitlesupplementary
\appendix
\makeatletter\let\Hy@backout\@gobble\makeatother

\noindent This supplement gives implementation details (\cref{sec:supp-impl}), the evaluation
pipeline (\cref{sec:supp-eval}), the reproduction of the baselines (\cref{sec:supp-baselines}),
extended benchmark results with paired tests (\cref{sec:supp-benchmark}), the random-label control
(\cref{sec:supp-random}), per-layer results of the depth analysis (\cref{sec:supp-depth}), the label
merging (\cref{sec:supp-merge}), further ablations (\cref{sec:supp-ablations}), the concept sets
of the cross-layer analysis and two further anchors (\cref{sec:supp-circuits}), and further
qualitative examples: the median neuron of each benchmark layer and hard-to-describe neurons
(\cref{sec:supp-qualitative}).

\section{Implementation details}
\label{sec:supp-impl}

\paragraph{Subject models and preprocessing.}
ResNet18 and ViT-B/16 use the torchvision ImageNet-1k weights (\texttt{IMAGENET1K\_V1}), and
ResNet50-P365 uses the checkpoint released with Places365~\cite{zhou2017places}. Every image that
reaches a subject model, whether a probing, synthesized or control image, is resized to 256 pixels on
its shorter side, center-cropped to $224\times224$ and normalized with the ImageNet mean and standard
deviation. The exemplars passed to the clustering encoder and the labeler are these $224\times224$
crops: the labeler receives each crop in full, and the default preprocessing of DINOv2 resizes it to
256 pixels and keeps the central $224\times224$.

\paragraph{Model versions.}
We load the pretrained models from Hugging Face at fixed revisions: DINOv2 ViT-L/14
(\nolinkurl{facebook/dinov2-large}, revision \texttt{47b73ee}), Qwen3.5-9B
(\nolinkurl{Qwen/Qwen3.5-9B}, revision \texttt{c202236}), Stable Diffusion 3.5 Large
(\nolinkurl{stabilityai/stable-diffusion-3.5-large}, revision \texttt{ceddf0a}) and the OpenCLIP
ViT-L/14 text encoder (\nolinkurl{laion/CLIP-ViT-L-14-laion2B-s32B-b82K}, revision \texttt{1627032}).

\paragraph{Percentile sampling.}
The probing set is the ImageNet-21k Winter 2021 release (13{,}151{,}276 images), streamed once in a
shuffled order fixed by a seed, in batches of 64. Per neuron, the $P^2$ estimator~\cite{jain1985p2} keeps 101 markers, one
per level of $\mathcal{Q}$ (\cref{eq:sampling}) and one for the running minimum, initialized from the
first 101 images of the stream; each level keeps the image whose feature is closest to its current
estimate. The image at the running minimum is discarded, and an image kept by several levels enters
clustering once. On the four benchmark layers, this leaves 72--93 distinct exemplars per neuron on
average.

\paragraph{Concept clustering.}
DINOv2 ViT-L/14~\cite{oquab2024dinov2} embeds each exemplar with its default preprocessing as the
1024-dimensional CLS output of its final layer norm. The mean embedding used for centering
(\cref{sec:method-clustering}) is computed once from 20k randomly drawn ImageNet-21k images and shared
by all subject models and layers. $k$-means runs with 20 initializations and a fixed seed. Every
neuron in every evaluated layer receives $k=5$ clusters (median 14--17 exemplars per cluster on the
benchmark layers).

\paragraph{Concept labeling.}
For each cluster, the 8 exemplars closest to its centroid (Euclidean distance in the centered
embedding space) precede the text prompt in one user message to Qwen3.5-9B~\cite{qwen2026qwen35}
(bfloat16), after a fixed system prompt (\cref{fig:supp-prompts}). Decoding is greedy with at most
160 new tokens. We keep the first line of the response, strip quotation marks, a leading list
marker or ``Concept:'' and trailing punctuation, and truncate it at 30 words, a cap that no description reaches: the 1{,}000 benchmark descriptions have 10 to 28 words
(mean 17.4), and 10 of them exceed the 25 words that the prompt asks for.

\paragraph{Description scoring.}
Stable Diffusion 3.5 Large~\cite{esser2024sd3} (bfloat16) synthesizes the $m=30$ images of each
description at $1024\times1024$ pixels with 28 denoising steps, guidance scale 4.5 and no negative
prompt. The seed of each image is a fixed function of the neuron, the description's index and the
image index; it depends neither on the method nor on the description's text. The control activations are computed once per subject model on the full
validation split (ImageNet-1k: 50{,}000 images; Places365: 36{,}500) and shared by all methods. Every
run scores all 50 neurons, and re-scoring images generated earlier for the same descriptions
reproduces their activations exactly. AUROC
counts ties as one half (\cref{eq:auroc}), and MAD uses the sample standard deviation of the control
activations (\cref{eq:mad}). All confidence intervals, in the paper and in this supplement, are 95\%
percentile bootstrap intervals of the mean over neurons with 10{,}000 resamples.

\paragraph{Polysemanticity measures.}
Descriptions are embedded with the text encoder of OpenCLIP ViT-L/14
(\texttt{laion2B-s32B-b82K})~\cite{cherti2023openclip}, and cosine similarities are computed between
$\ell_2$-normalized embeddings. The merge settings are in \cref{sec:supp-merge}.

\paragraph{Compute.}
Each step runs on a single NVIDIA A100 GPU with 80\,GB of memory. \Cref{tab:supp-runtime} lists the wall-clock time
per layer of 50 neurons. The ImageNet-21k pass and image synthesis dominate; clustering, labeling and
the polysemanticity measures take minutes or less.

\begin{table}[t]
  \caption{\textbf{Wall-clock time per layer} of 50 neurons on one GPU, from the run logs.}
  \label{tab:supp-runtime}
  \centering
  \small
  \begin{tabular}{@{}llr@{}}
    \toprule
    Step & Work per layer & Time \\
    \midrule
    Percentile sampling & 13.2M images, ResNets & 12.5--15.6\,h \\
                        & 13.2M images, ViT-B/16 & 19.8--20.7\,h \\
    Concept clustering & ${\leq}\,5{,}000$ exemplars & ${<}\,2$\,min \\
    Concept labeling & 250 clusters & 5.5--6\,min \\
    Description scoring & 7{,}500 synthesized images & 29--31\,h \\
    Polysemanticity & 250 descriptions & ${<}\,1$\,min \\
    \bottomrule
  \end{tabular}
\end{table}

\section{Evaluation pipeline}
\label{sec:supp-eval}

\begin{figure}[t]
  \centering
  \includegraphics[width=\linewidth]{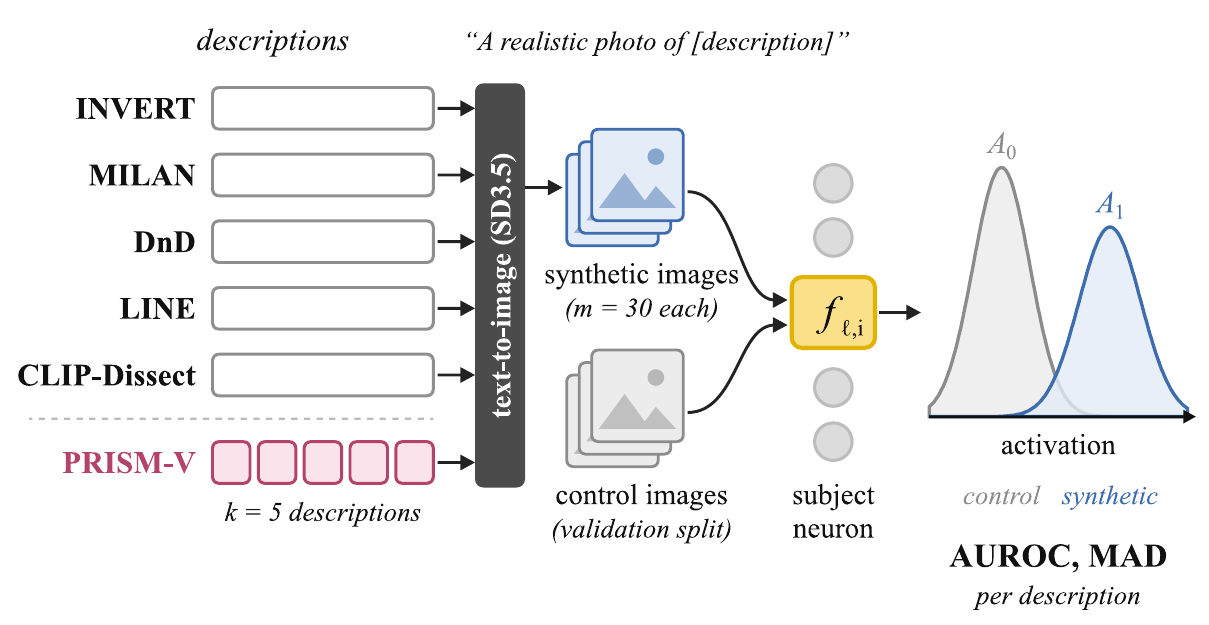}
  \caption{\textbf{Description scoring.} Every description, one per single-label method and $k=5$
  per neuron for \method, is rendered with the same prompt into $m=30$ synthetic images. The
  subject neuron's activations on them ($A_1$) are compared with its activations on natural images
  of the validation split ($A_0$) by AUROC and MAD (\cref{eq:auroc,eq:mad}). Adapted from
  CoSy~\cite{kopf2024cosy}.}
  \label{fig:supp-eval}
\end{figure}

\Cref{fig:supp-eval} summarizes how a description is scored (\cref{sec:method-eval}). A
text-to-image model renders the concept that the description names, and the subject neuron's
response to these images is compared with its response to natural images. Every description,
whether the single label of a baseline or one of the $k$ descriptions of \method, is rendered with the
same prompt, ``A realistic photo of [description]'', which sets a photographic style and adds no
content, and with seeds that do not depend on the method (\cref{sec:supp-impl}). Each description of \method is scored on
its own; the best and mean description of a neuron are taken over these $k$ scores.

AUROC (\cref{eq:auroc}) is the fraction of pairs of a control and a synthesized image in which the
synthesized image activates the neuron more strongly: 0.5 means no difference, and 1 means that
every synthesized image exceeds every control image. It depends only on the ranking of the
activations. MAD (\cref{eq:mad}) is the difference of the mean activations in standard deviations
of the control activations; it also reflects how far the synthesized images exceed the control, but
on some layers, such as the ViT-B/16 MLP blocks, its mean over neurons can be dominated by a few
very large values (\cref{sec:supp-depth}). For neuron
344 of \cref{fig:pipeline}, the images of MILAN's ``nature'' (AUROC 0.788, MAD 0.95) exceed a
control image in 79\% of pairs, by 0.95 control standard deviations on average, whereas those of the
stalactite description of \method (0.995, 4.69) exceed almost every control image, by 4.7
standard deviations.

The polysemanticity measures (\cref{sec:method-eval}) use only the text of a neuron's $k$
descriptions: they require no image synthesis, and the description scores enter only through the
AUROC filter of $\kappa^{+}$.

Compared with CoSy's evaluation~\cite{kopf2024cosy}, we change the rendering in three ways:
Stable Diffusion 3.5 Large instead of Stable Diffusion XL, $m=30$ instead of 50 images per
description, and one prompt for all subject models instead of a prompt per dataset. As in CoSy, the
control set is the validation split of the subject model's training data. On the three of our layers for
which CoSy reports numbers (its Tab.~3), the mean AUROC of each of the three baselines that
CoSy evaluates is within 0.04 of CoSy's published value. MILAN scores lowest in both; INVERT scores
above CLIP-Dissect on ViT-B/16 in both and within 0.01 of it on ResNet18 in both. On
ResNet50-P365, whose 50 neurons differ from CoSy's (\cref{sec:supp-baselines}), CLIP-Dissect
scores above INVERT here (0.96 \vs 0.93) and below it in CoSy (0.92 \vs 0.94).

\section{Baseline reproduction}
\label{sec:supp-baselines}

\begin{table}[t]
  \caption{\textbf{Source of the baseline descriptions}, one per neuron and method. CoSy, LINE:
  published by these authors; gen.: generated by us with the authors' code for our 50 neurons.}
  \label{tab:supp-baseline-sources}
  \centering
  \small
  \begin{tabular}{@{}lccc@{}}
    \toprule
    Layer & \shortstack{INVERT, MILAN,\\CLIP-Dissect} & DnD & LINE \\
    \midrule
    ResNet18 \texttt{layer1} & CoSy & gen. & LINE \\
    ResNet18 \texttt{layer4} & CoSy & gen. & gen. \\
    ResNet50-P365 \texttt{layer4} & CoSy & gen. & gen. \\
    ViT-B/16 CLS & CoSy & gen. & gen. \\
    \bottomrule
  \end{tabular}
\end{table}

\paragraph{Published descriptions.}
\Cref{tab:supp-baseline-sources} shows which baseline descriptions are published and which we generate.
The INVERT, CLIP-Dissect and MILAN descriptions are the files that CoSy publishes for these layers
(commit \texttt{3e0589a})~\cite{kopf2024cosy}, used byte-identical and read as CoSy's evaluation
code reads them: INVERT verbatim, MILAN lowercased, and CLIP-Dissect verbatim, including its
comma-separated synonym lists such as ``French horn, horn''. CoSy publishes descriptions for every
unit of these layers. For ResNet18 \texttt{layer1}, LINE publishes descriptions of all 64
units~\cite{zaigrajew2026line} (commit \texttt{5e42804}); we use the descriptions as published and
not the scores that the file also lists.

\paragraph{Neurons and units.}
For ResNet18 and ViT-B/16, the 50 neurons of a layer are the random draw of CoSy's evaluation code
(seed 42); for ResNet50-P365, they are a uniform draw of our own with a fixed seed, made with
NumPy before we generated or scored any description for this model (3 of its 50 neurons are in CoSy's
draw). Since CoSy publishes descriptions for every unit, either draw yields a description of every
method for every neuron. All methods describe the
same unit: CoSy's ResNet units are the spatial mean of the post-ReLU block output, \ie our GAP
feature, and its ViT-B/16 unit is the CLS token of the encoder output, which ends in the final layer
norm, \ie our \texttt{encoder.ln} unit. DnD and LINE pool these layers in the same way.

\paragraph{Describe-and-Dissect.}
DnD publishes no descriptions for these layers, so we generate them with the authors' code
(commit \texttt{d94fd2a}) for our neurons. DnD captions a neuron's highly activating images, lets a language
model summarize the captions into candidate concepts, and ranks the candidates with images generated
from them~\cite{bai2025dnd}. Of DnD's models, we replace only the language model: the paper uses GPT-3.5 Turbo, which
is no longer available~\cite{openai2026gpt35}, and the released code defaults to GPT-4 Turbo. We use
Qwen3.5-9B~\cite{qwen2026qwen35}, the labeler of \method, in non-thinking mode at DnD's sampling
temperature of 0.3, with DnD's prompts unchanged; given identical mocked responses of the
language model, the original and the modified code produce identical outputs. DnD's own ablation replaces GPT-3.5 Turbo
with GPT-4 Turbo or LLaMA2 and finds higher CLIP and mpnet similarity to ground-truth class names with
both~\cite{bai2025dnd}. The other models are those of the released code: Stable Diffusion v1-4, BLIP
base and CLIP ViT-B/16. The probing data is the one CoSy uses for the other baselines, a
class-balanced 50k-image subset of each model's training set (50 images per ImageNet-1k class, 136 or
137 per Places365 class), instead of DnD's default of ImageNet validation and Broden images. We draw
the subset with a fixed seed, since CoSy does not publish it; it is disjoint from our control sets. For ViT-B/16,
we disable DnD's attention crops: the released code computes their heatmap from the whole CLS vector
without selecting the neuron, so the crops would be identical for every neuron. We also fix DnD's
random seeds and score its top-ranked description.

\paragraph{DnD validation.}
To test the modified code and the language model in isolation, we rerun DnD on 10 random neurons
among the 50 ResNet50 (ImageNet-1k) \texttt{layer4} neurons whose descriptions the DnD repository
publishes. Subject model, layer, neurons and all other models and settings are those of the
released code; besides the language model, the only difference is the probing data: ImageNet
validation, one of the probing options of the released code, instead of its default, which adds
Broden images to ImageNet validation. Our
top-ranked description names the same concept as the published one for 8 of the 10 neurons, \eg
``barbell exercises'' \vs ``fitness exercises'' and ``various desserts'' \vs ``desserts and
sweets''; the other two differ (``outdoor picnic setting'' \vs ``desert-themed objects'',
``marine and terrestrial life'' \vs ``nature and man-made structures''). No description matches its
counterpart word for word, as expected for a generative method whose outputs vary between runs. The
text-embedding cosine similarity of the two descriptions of a neuron is 0.61 (mpnet) and 0.88
(CLIP), against 0.19 and 0.75 for descriptions of different neurons.

\paragraph{LINE.}
LINE publishes descriptions of 100 random units per layer, which include only 5, 2 and 8 of our 50
neurons on ResNet18 \texttt{layer4}, ResNet50-P365 and ViT-B/16. For these layers, we run the authors'
code (commit \texttt{5e42804}) unmodified on our neurons with the settings of the published runs: SDXL
base 1.0, Llama-3.1-8B-Instruct, 10 iterations followed by the summary step, 5 generated images per
concept and seed 42~\cite{zaigrajew2026line}. LINE starts every neuron's list of concepts from 10
ImageNet-1k class names, the 5 classes of highest mean activation on ImageNet validation images and
5 random classes, for every subject model including ResNet50-P365. The scored description is the top
concept of the final list, the one that LINE publishes; 39, 29 and 40 of the 50 final descriptions on
the three layers are class names from the initial list. The ImageNet validation images also form our
control set for ResNet18 and ViT-B/16, but LINE uses them only to rank the class names. Besides the
neuron ids, the only difference in the inputs to the published runs is the draw of the 5 random
classes, which the released code takes in file-system order.

\paragraph{LINE validation.}
We rerun LINE's own published job for ResNet18 \texttt{avgpool}, the first 50 of its 100 units, in
our environment. For all 50 units, the 5 classes of highest mean activation are in LINE's published
initial list. Concepts proposed in both runs receive scores that differ by a median of 0.3\% of the
published score (2 of 364 shared concepts by more than 5\%). The final description is identical for 35 of the 50 units:
Llama samples its proposals at temperature 0.5, so the runs diverge once any score differs slightly.
As in the published run, 39 of the 50 final descriptions are class names from the initial list.

\section{Extended benchmark results}
\label{sec:supp-benchmark}

\begin{table*}[t]
  \caption{\textbf{Distribution of the description scores over the 50 neurons of each layer.}
  AUROC: median, interquartile range, minimum, and the number of neurons whose description scores
  at most 0.5 (unsupported) or at least 0.9; means and confidence intervals are in \cref{tab:benchmark}.
  MAD: percentage of positive scores, as in \cref{tab:benchmark}.}
  \label{tab:supp-dist}
  \centering
  \small
  \begin{tabular}{@{}lcccccc@{}}
    \toprule
    & \multicolumn{5}{c}{AUROC} & \\
    \cmidrule(lr){2-6}
    Method & median & 25th--75th pct. & min & $\leq 0.5$ & $\geq 0.9$ & MAD (\%) \\
    \midrule
    \multicolumn{7}{@{}l}{\emph{ResNet18 \texttt{layer1}}} \\
    MILAN & 0.601 & 0.288--0.833 & 0.002 & 22 & 9 & 56.00 \\
    DnD & 0.741 & 0.406--0.950 & 0.066 & 15 & 16 & 70.00 \\
    CLIP-Dissect & 0.772 & 0.560--0.870 & 0.084 & 11 & 8 & 80.00 \\
    INVERT & 0.863 & 0.768--0.936 & 0.204 & 2 & 19 & 96.00 \\
    LINE & 0.885 & 0.805--0.951 & 0.172 & 4 & 23 & 90.00 \\
    \method (best) & 0.997 & 0.979--0.999 & 0.799 & 0 & 47 & 100.00 \\
    \midrule
    \multicolumn{7}{@{}l}{\emph{ResNet18 \texttt{layer4}}} \\
    MILAN & 0.572 & 0.424--0.797 & 0.085 & 18 & 8 & 62.00 \\
    DnD & 0.881 & 0.551--0.981 & 0.268 & 8 & 25 & 80.00 \\
    CLIP-Dissect & 0.985 & 0.953--0.996 & 0.307 & 1 & 43 & 96.00 \\
    INVERT & 0.982 & 0.930--0.995 & 0.344 & 1 & 42 & 96.00 \\
    LINE & 0.992 & 0.981--0.997 & 0.800 & 0 & 48 & 100.00 \\
    \method (best) & 0.998 & 0.995--0.999 & 0.891 & 0 & 49 & 100.00 \\
    \midrule
    \multicolumn{7}{@{}l}{\emph{ResNet50-P365 \texttt{layer4}}} \\
    MILAN & 0.666 & 0.431--0.835 & 0.093 & 14 & 8 & 72.00 \\
    DnD & 0.963 & 0.835--0.989 & 0.382 & 1 & 33 & 96.00 \\
    CLIP-Dissect & 0.987 & 0.935--0.997 & 0.729 & 0 & 43 & 100.00 \\
    INVERT & 0.984 & 0.948--0.994 & 0.261 & 2 & 43 & 94.00 \\
    LINE & 0.983 & 0.920--0.994 & 0.511 & 0 & 42 & 96.00 \\
    \method (best) & 0.999 & 0.995--0.999 & 0.963 & 0 & 50 & 100.00 \\
    \midrule
    \multicolumn{7}{@{}l}{\emph{ViT-B/16 CLS}} \\
    MILAN & 0.518 & 0.425--0.723 & 0.047 & 20 & 1 & 58.00 \\
    DnD & 0.611 & 0.426--0.720 & 0.172 & 15 & 1 & 70.00 \\
    CLIP-Dissect & 0.874 & 0.681--0.953 & 0.149 & 4 & 18 & 92.00 \\
    INVERT & 0.946 & 0.910--0.971 & 0.054 & 1 & 39 & 96.00 \\
    LINE & 0.961 & 0.938--0.986 & 0.565 & 0 & 40 & 100.00 \\
    \method (best) & 0.974 & 0.948--0.992 & 0.746 & 0 & 45 & 100.00 \\
    \bottomrule
  \end{tabular}
\end{table*}

This section extends \cref{tab:benchmark}: score distributions over the 50 neurons of each layer
(\cref{tab:supp-dist}), paired tests against each baseline (\cref{tab:supp-tests}) and between the
baselines (\cref{tab:supp-pairs}), the hedged descriptions of DnD, all $k$ descriptions of \method
(\cref{tab:supp-all}), the neurons used to develop the labeling prompt, and a second text-to-image
model.

\paragraph{Score distributions.}
\Cref{tab:supp-dist} shows the distributions behind the means of \cref{tab:benchmark}. The best
description of \method scores at least 0.746 AUROC for every neuron of the four layers, and its
median is 0.97--1.00. Among the baselines, the description is unsupported (AUROC $\leq 0.5$) for at most 2 of the
50 neurons of a layer with INVERT and 4 with LINE, whereas MILAN has 14--22 such neurons and DnD up to 15.

\begin{table}[t]
  \caption{\textbf{Paired comparison of the best description of \method with each baseline.} Mean
  difference over the 50 neurons, neurons on which \method scores higher ($>$) / lower ($<$), and the $p$-value
  of the two-sided Wilcoxon signed-rank test, Holm-corrected over the 40 comparisons of the table.}
  \label{tab:supp-tests}
  \centering
  \footnotesize
  \setlength{\tabcolsep}{3pt}
  \begin{tabular}{@{}lcccccc@{}}
    \toprule
    & \multicolumn{3}{c}{AUROC} & \multicolumn{3}{c}{MAD} \\
    \cmidrule(lr){2-4} \cmidrule(l){5-7}
    Baseline & $\Delta$ & $>$/$<$ & $p$ & $\Delta$ & $>$/$<$ & $p$ \\
    \midrule
    \multicolumn{7}{@{}l}{\emph{ResNet18 \texttt{layer1}}} \\
    MILAN & $+$0.434 & 49/1 & $2{\times}10^{-13}$ & $+$3.02 & 46/4 & $2{\times}10^{-9}$ \\
    DnD & $+$0.307 & 48/2 & $4{\times}10^{-12}$ & $+$2.72 & 49/1 & $2{\times}10^{-12}$ \\
    CLIP-Dissect & $+$0.276 & 49/1 & $5{\times}10^{-13}$ & $+$2.67 & 49/1 & $1{\times}10^{-13}$ \\
    INVERT & $+$0.148 & 47/3 & $3{\times}10^{-10}$ & $+$2.25 & 48/2 & $4{\times}10^{-12}$ \\
    LINE & $+$0.154 & 47/3 & $5{\times}10^{-10}$ & $+$2.00 & 43/7 & $5{\times}10^{-9}$ \\
    \midrule
    \multicolumn{7}{@{}l}{\emph{ResNet18 \texttt{layer4}}} \\
    MILAN & $+$0.391 & 50/0 & $7{\times}10^{-14}$ & $+$5.08 & 50/0 & $7{\times}10^{-14}$ \\
    DnD & $+$0.215 & 45/5 & $1{\times}10^{-10}$ & $+$3.26 & 45/5 & $3{\times}10^{-9}$ \\
    CLIP-Dissect & $+$0.056 & 44/6 & $2{\times}10^{-8}$ & $+$1.68 & 42/8 & $2{\times}10^{-6}$ \\
    INVERT & $+$0.060 & 41/9 & $7{\times}10^{-9}$ & $+$2.13 & 43/7 & $2{\times}10^{-8}$ \\
    LINE & $+$0.015 & 40/10 & $8{\times}10^{-6}$ & $+$1.08 & 35/15 & $3{\times}10^{-4}$ \\
    \midrule
    \multicolumn{7}{@{}l}{\emph{ResNet50-P365 \texttt{layer4}}} \\
    MILAN & $+$0.376 & 49/1 & $1{\times}10^{-13}$ & $+$5.95 & 49/1 & $3{\times}10^{-13}$ \\
    DnD & $+$0.102 & 46/4 & $5{\times}10^{-11}$ & $+$3.07 & 45/5 & $3{\times}10^{-10}$ \\
    CLIP-Dissect & $+$0.038 & 43/7 & $2{\times}10^{-7}$ & $+$2.13 & 41/9 & $2{\times}10^{-6}$ \\
    INVERT & $+$0.065 & 43/7 & $5{\times}10^{-8}$ & $+$2.70 & 44/6 & $9{\times}10^{-9}$ \\
    LINE & $+$0.062 & 50/0 & $7{\times}10^{-14}$ & $+$2.69 & 49/1 & $2{\times}10^{-13}$ \\
    \midrule
    \multicolumn{7}{@{}l}{\emph{ViT-B/16 CLS}} \\
    MILAN & $+$0.405 & 50/0 & $7{\times}10^{-14}$ & $+$2.21 & 49/1 & $1{\times}10^{-13}$ \\
    DnD & $+$0.372 & 50/0 & $7{\times}10^{-14}$ & $+$2.05 & 50/0 & $7{\times}10^{-14}$ \\
    CLIP-Dissect & $+$0.160 & 39/11 & $9{\times}10^{-7}$ & $+$1.10 & 40/10 & $6{\times}10^{-7}$ \\
    INVERT & $+$0.053 & 34/16 & 0.02 & $+$0.71 & 40/10 & $4{\times}10^{-5}$ \\
    LINE & $+$0.023 & 32/18 & 0.12 & $+$0.46 & 36/14 & 0.005 \\
    \bottomrule
  \end{tabular}
\end{table}

\paragraph{Paired tests.}
We compare the best description of \method with each baseline neuron by neuron, with the two-sided
Wilcoxon signed-rank test~\cite{wilcoxon1945individual}, Holm-corrected over the 40 comparisons of
five baselines, four layers and two metrics~\cite{holm1979simple} (\cref{tab:supp-tests}). The
difference is significant ($p<0.05$) in 39 of the 40 comparisons. The exception is the AUROC of LINE
on ViT-B/16 ($+0.023$, higher for 32 of 50 neurons, $p=0.12$), where the MAD difference is
significant ($+0.46$, $p=0.005$). Pooled over the four layers, the best description of \method
exceeds LINE by 0.064 AUROC and scores higher for 169 of the 200 neurons ($p<10^{-18}$).

\begin{table}[t]
  \caption{\textbf{Paired comparison of the baselines}, mean AUROC difference over the 50 neurons.
  Bold: $p<0.05$ (two-sided Wilcoxon signed-rank test, Holm-corrected over the 80 AUROC and MAD
  comparisons of the 10 pairs on four layers).}
  \label{tab:supp-pairs}
  \centering
  \footnotesize
  \setlength{\tabcolsep}{2pt}
  \begin{tabular}{@{}lcccc@{}}
    \toprule
    & \multicolumn{2}{c}{ResNet18} & ResNet50-P365 & ViT-B/16 \\
    \cmidrule(lr){2-3}
    Pair & \texttt{layer1} & \texttt{layer4} & \texttt{layer4} & CLS \\
    \midrule
    LINE $-$ INVERT & $-$0.006 & $+$0.045 & $+$0.003 & $+$0.030 \\
    LINE $-$ CLIP-Dissect & \textbf{$+$0.122} & $+$0.041 & $-$0.024 & \textbf{$+$0.137} \\
    LINE $-$ DnD & \textbf{$+$0.153} & \textbf{$+$0.200} & $+$0.040 & \textbf{$+$0.349} \\
    LINE $-$ MILAN & \textbf{$+$0.280} & \textbf{$+$0.376} & \textbf{$+$0.314} & \textbf{$+$0.382} \\
    INVERT $-$ CLIP-Dissect & $+$0.128 & $-$0.004 & $-$0.027 & \textbf{$+$0.107} \\
    INVERT $-$ DnD & \textbf{$+$0.159} & \textbf{$+$0.154} & $+$0.037 & \textbf{$+$0.320} \\
    INVERT $-$ MILAN & \textbf{$+$0.286} & \textbf{$+$0.330} & \textbf{$+$0.311} & \textbf{$+$0.352} \\
    CLIP-Dissect $-$ DnD & $+$0.031 & \textbf{$+$0.159} & \textbf{$+$0.065} & \textbf{$+$0.212} \\
    CLIP-Dissect $-$ MILAN & $+$0.158 & \textbf{$+$0.335} & \textbf{$+$0.338} & \textbf{$+$0.245} \\
    DnD $-$ MILAN & $+$0.127 & \textbf{$+$0.176} & \textbf{$+$0.274} & $+$0.033 \\
    \bottomrule
  \end{tabular}
\end{table}

\paragraph{Baselines among themselves.}
\Cref{tab:supp-pairs} compares the baselines with each other in AUROC. MILAN scores lowest on every
layer and significantly below LINE and INVERT on all four. LINE and INVERT do not differ
significantly on any layer. DnD scores significantly below LINE and INVERT on every layer except
ResNet50-P365. The MAD differences have the same sign as the AUROC differences in 39 of the 40
cells; 18 of them are significant.

\paragraph{Hedged DnD descriptions.}
DnD descriptions that contain ``various'', ``diverse'' or ``everyday'', such as ``various caged
animals'', make up 17, 11 and 32 of the 50 descriptions on ResNet18 \texttt{layer4},
ResNet50-P365 and ViT-B/16 and score lower than the other DnD descriptions of the same layer: AUROC
0.639 \vs 0.852, 0.806 \vs 0.918 and 0.553 \vs 0.643. On \texttt{layer1}, where DnD scores 0.672
on average, the 8 such descriptions score like the others (0.679 \vs 0.671).

\begin{table}[t]
  \caption{\textbf{All $k=5$ descriptions of \method} on the benchmark layers: share of the 250
  descriptions per layer by AUROC, mean number of descriptions per neuron with AUROC $\geq 0.9$, and
  number of neurons with at least 3 or all 5 such descriptions.}
  \label{tab:supp-all}
  \centering
  \footnotesize
  \setlength{\tabcolsep}{3pt}
  \begin{tabular}{@{}lcccccc@{}}
    \toprule
    & \multicolumn{3}{c}{descriptions (\%)} & per neuron & \multicolumn{2}{c}{neurons} \\
    \cmidrule(lr){2-4} \cmidrule(lr){5-5} \cmidrule(l){6-7}
    Layer & $\geq 0.9$ & $\geq 0.7$ & $\leq 0.5$ & $\geq 0.9$ & $\geq 3$ & 5 \\
    \midrule
    ResNet18 \texttt{layer1} & 54.4 & 77.2 & 13.6 & 2.72 & 28 & 7 \\
    ResNet18 \texttt{layer4} & 87.6 & 97.2 & 0.8 & 4.38 & 47 & 30 \\
    ResNet50-P365 \texttt{layer4} & 85.6 & 96.8 & 1.6 & 4.28 & 48 & 27 \\
    ViT-B/16 CLS & 40.0 & 67.6 & 14.4 & 2.00 & 20 & 1 \\
    \bottomrule
  \end{tabular}
\end{table}

\paragraph{All descriptions of \method.}
\Cref{tab:supp-all} details the mean row of \cref{tab:benchmark}. On the two \texttt{layer4}
layers, 86--88\% of all descriptions reach an AUROC of 0.9, and only 0.8--1.6\% are unsupported
(AUROC $\leq 0.5$); 47 and 48 of the 50 neurons have at least three descriptions of AUROC $\geq 0.9$.
On ResNet18 \texttt{layer1} and the ViT-B/16 CLS unit, 54\% and 40\% of the descriptions reach 0.9
and 14\% are unsupported, which lowers the mean row there (\cref{sec:exp-benchmark}).

\paragraph{Prompt development and benchmark neurons.}
The labeling prompt was developed on 60 ResNet18 \texttt{layer4} and 20 ViT-B/16 block-11 MLP
neurons (\cref{sec:exp-design}). Five of the 60 (80, 89, 127, 220 and 223) are among the 50
benchmark neurons of ResNet18 \texttt{layer4}; the other benchmark layers and the 50 block-11 neurons
of the depth analysis contain none of these neurons. Without them ($n=45$), the best description
scores 0.994 AUROC and each baseline significantly lower, 0.605--0.979 (Holm-corrected $p<10^{-5}$).

\paragraph{Second text-to-image model.}
Re-scoring with Stable Diffusion XL base 1.0, the generator of CoSy's evaluation and of LINE's label
search, at its default settings changes every method's mean AUROC on ResNet18 \texttt{layer4} by at
most 0.016; \method remains first, with all ten paired differences significant (Holm-corrected
$p \leq 0.007$).

\begin{table*}[t]
  \caption{\textbf{Random-label control}, reported as in \cref{tab:benchmark}: AUROC mean with 95\%
  confidence interval and MAD as the percentage of positive scores, over the 50 neurons of each layer
  (mean rows: over all 250 descriptions). \method: each neuron's own $k=5$ descriptions
  (\cref{tab:benchmark}). Random: each neuron receives the $k=5$ descriptions of another neuron;
  pooled: 5 descriptions drawn from those of all other neurons. Random rows: mean over 2{,}000
  reassignments, with the 2.5th--97.5th percentile of AUROC over the reassignments in parentheses.}
  \label{tab:supp-random}
  \centering
  \footnotesize
  \setlength{\tabcolsep}{4pt}
  \begin{tabular}{@{}lcccccccc@{}}
    \toprule
    & \multicolumn{2}{c}{ResNet18 \texttt{layer1}} & \multicolumn{2}{c}{ResNet18 \texttt{layer4}}
    & \multicolumn{2}{c}{ResNet50-P365 \texttt{layer4}} & \multicolumn{2}{c}{ViT-B/16 CLS} \\
    \cmidrule(lr){2-3} \cmidrule(lr){4-5} \cmidrule(lr){6-7} \cmidrule(l){8-9}
    Descriptions & AUROC & MAD (\%) & AUROC & MAD (\%) & AUROC & MAD (\%) & AUROC & MAD (\%) \\
    \midrule
    \method (best) & 0.98 (0.97--0.99) & 100.00 & 0.99 (0.99--1.00) & 100.00 & 1.00 (0.99--1.00) & 100.00 & 0.96 (0.94--0.97) & 100.00 \\
    \method (mean) & 0.81 (0.76--0.85) & 86.40 & 0.95 (0.94--0.97) & 98.40 & 0.95 (0.93--0.97) & 97.60 & 0.77 (0.74--0.80) & 85.60 \\
    \midrule
    Random (best) & 0.79 (0.73--0.84) & 87.49 & 0.74 (0.69--0.78) & 81.81 & 0.73 (0.68--0.78) & 73.75 & 0.79 (0.75--0.83) & 96.20 \\
    Random (mean) & 0.49 (0.44--0.54) & 48.19 & 0.49 (0.45--0.53) & 37.17 & 0.47 (0.43--0.52) & 34.06 & 0.50 (0.47--0.53) & 50.22 \\
    Random, pooled (best) & 0.84 (0.80--0.88) & 94.53 & 0.78 (0.74--0.82) & 88.42 & 0.78 (0.74--0.82) & 83.82 & 0.79 (0.75--0.83) & 96.27 \\
    \bottomrule
  \end{tabular}
\end{table*}

\section{Random-label control}
\label{sec:supp-random}

Selecting the best of $k$ descriptions by their score also raises the score of descriptions unrelated
to the neuron; this control measures by how much. For each benchmark layer, we give every neuron the $k=5$ descriptions of another neuron and score
them on it. The reassignment is a random derangement of the 50 neurons: no neuron keeps its own
descriptions, and each set of descriptions is used once. No images are generated. We pass the 30
synthesized images of each of the 250 descriptions of a layer through the subject model, record the
activations of all 50 neurons and score every description on every neuron against that neuron's
control activations (\cref{eq:auroc,eq:mad}). Scored on its own neuron, each description reproduces
its score in \cref{tab:benchmark} to within $10^{-3}$ AUROC. Per neuron, we take the best of the five
reassigned descriptions with its own MAD and the mean over the five, as for \method, and average over
the neurons. \Cref{tab:supp-random} reports the mean over 2{,}000 derangements and, for AUROC, the interval
between their 2.5th and 97.5th percentiles.

\paragraph{Selection floor.}
The best of five unrelated descriptions reaches 0.73--0.79 AUROC, while their mean stays at chance
(0.47--0.50), with 34--50\% of the MAD scores positive. The best description of \method exceeds this floor by
0.19, 0.25, 0.27 and 0.17 AUROC on ResNet18 \texttt{layer1}, ResNet18 \texttt{layer4}, ResNet50-P365
and ViT-B/16, and the floor's 97.5th percentile stays below 0.85 on every layer. The mean over the
$k$ descriptions involves no selection; that of \method exceeds the random mean by 0.27--0.47 AUROC.
Drawing the five descriptions from those of all other neurons, instead of taking the set of one
neuron, raises the floor by 0.04--0.06 AUROC on the ResNet layers and leaves it unchanged on
ViT-B/16; the mean is unchanged.

\paragraph{Descriptions that drive many neurons.}
The floor lies above chance partly because some descriptions activate many neurons. On ResNet18 \texttt{layer1},
13.3\% of the pairs of a description and a neuron other than its own reach an AUROC of 0.9, against 5.5--7.3\%
on the other layers. Most of the descriptions that drive the most other neurons there describe
colorful patterns or textures that fill the frame, such as a field of tulips, which reaches 0.9 on
24 of the 49 other neurons. On the other layers, the most widely driving descriptions reach 0.9 on
8 to 11 other neurons.

\paragraph{Selecting on held-out images.}
The best description is chosen and scored on the same 30 synthesized images. To measure what this
adds, we choose the best description of each neuron on 15 of its 30 images and score it on the
other 15, over 5{,}000 random splits. AUROC is the mean over the synthesized images of the share of
control images that each one exceeds (\cref{eq:auroc}), so the score on 15 images estimates the same
quantity as the score on 30. The held-out score is 0.0004--0.004 AUROC lower than the reported one
(\cref{tab:supp-splithalf}), less than the margin of the best description of \method over the
strongest baseline on each layer (0.015--0.148, \cref{tab:benchmark}).

\begin{table}[t]
  \caption{\textbf{Selecting on held-out images.} Mean AUROC of the best description of \method,
  chosen and scored on all 30 synthesized images (\cref{tab:benchmark}), and chosen on 15 and scored
  on the other 15 (mean over 5{,}000 random splits).}
  \label{tab:supp-splithalf}
  \centering
  \small
  \begin{tabular}{@{}lccc@{}}
    \toprule
    Layer & all 30 & held out & difference \\
    \midrule
    ResNet18 \texttt{layer1} & 0.9794 & 0.9755 & $-$0.0039 \\
    ResNet18 \texttt{layer4} & 0.9944 & 0.9934 & $-$0.0011 \\
    ResNet50-P365 \texttt{layer4} & 0.9958 & 0.9954 & $-$0.0004 \\
    ViT-B/16 CLS & 0.9578 & 0.9547 & $-$0.0030 \\
    \bottomrule
  \end{tabular}
\end{table}

\begin{table*}[t]
  \caption{\textbf{Description quality by layer}, 50 neurons per layer, reported as in
  \cref{tab:benchmark}: AUROC mean with 95\% bootstrap confidence interval and MAD as the percentage
  of positive scores (for the \emph{mean} aggregation, over all 250 descriptions). Unsupported: mean
  number of a neuron's $k=5$ descriptions with AUROC $\leq 0.5$, which do not count as concepts
  (\cref{sec:method-eval}).}
  \label{tab:supp-depth-quality}
  \centering
  \footnotesize
  \setlength{\tabcolsep}{4pt}
  \begin{tabular}{@{}lccccc@{}}
    \toprule
    & \multicolumn{2}{c}{AUROC} & \multicolumn{2}{c}{MAD (\%)} & \\
    \cmidrule(lr){2-3} \cmidrule(lr){4-5}
    Layer & best & mean & best & mean & Unsupported \\
    \midrule
    ResNet18 \texttt{layer1} & 0.98 (0.97--0.99) & 0.81 (0.76--0.85) & 100.00 & 86.40 & 0.68 \\
    ResNet18 \texttt{layer2} & 0.96 (0.93--0.99) & 0.81 (0.76--0.86) & 98.00 & 86.80 & 0.76 \\
    ResNet18 \texttt{layer3} & 0.98 (0.97--0.99) & 0.86 (0.83--0.89) & 100.00 & 91.60 & 0.42 \\
    ResNet18 \texttt{layer4} & 0.99 (0.99--1.00) & 0.95 (0.94--0.97) & 100.00 & 98.40 & 0.04 \\
    \midrule
    ViT-B/16 block 3 & 0.89 (0.85--0.92) & 0.68 (0.63--0.72) & 100.00 & 76.80 & 1.28 \\
    ViT-B/16 block 6 & 0.88 (0.84--0.91) & 0.63 (0.59--0.67) & 98.00 & 64.80 & 1.68 \\
    ViT-B/16 block 9 & 0.98 (0.97--0.99) & 0.82 (0.79--0.85) & 100.00 & 89.60 & 0.54 \\
    ViT-B/16 block 11 & 0.98 (0.97--0.99) & 0.89 (0.85--0.92) & 100.00 & 95.20 & 0.28 \\
    \midrule
    ResNet50-P365 \texttt{layer4} & 1.00 (0.99--1.00) & 0.95 (0.93--0.97) & 100.00 & 97.60 & 0.08 \\
    ViT-B/16 CLS & 0.96 (0.94--0.97) & 0.77 (0.74--0.80) & 100.00 & 85.60 & 0.72 \\
    \bottomrule
  \end{tabular}
\end{table*}

\section{Depth analysis}
\label{sec:supp-depth}

\Cref{tab:supp-depth-quality,tab:supp-depth-poly} list, for each of the ten evaluated layers, the
scores behind \cref{sec:exp-depth} and \cref{fig:depth}. All layers follow the
benchmark protocol: 50 random neurons without filtering, $k=5$ descriptions per neuron, and the full
ImageNet-1k validation split as control (Places365 for ResNet50-P365). The ViT-B/16 MLP neurons are
the post-GELU units of the block's MLP, pooled by GAP over the 196 patch tokens; the 50 neurons are
the same indices in every block.

\paragraph{Description quality.}
On ResNet18, MAD follows AUROC: from \texttt{layer1} to \texttt{layer4}, the share of all descriptions
with a positive MAD rises from 86\% to 98\%, while unsupported descriptions fall from 0.68 to 0.04 per
neuron. The best description has a positive MAD for 98--100\%
of the neurons on every layer. ViT-B/16 blocks 3 and 6 have the most unsupported descriptions, 1.28
and 1.68 per neuron, and the lowest share of positive MAD among all descriptions (77\% and 65\%).

\paragraph{MAD on the ViT-B/16 MLP layers.}
On the MLP layers of ViT-B/16, the mean MAD of the best description exceeds its median, most at
block 3 (3.79 \vs 1.66) and block 9 (6.33 \vs 3.14). A few neurons respond to the images of their
best description far more strongly than to the control images and reach a MAD of up to 63.6
(block 9). AUROC and the share of positive MAD scores in \cref{tab:supp-depth-quality} are not
affected by such values.

\begin{table}[t]
  \caption{\textbf{Sparse neurons} of the ViT-B/16 MLP blocks: neurons with at least 80\% of the 100
  grid exemplars at the activation floor (Floor), their median number of distinct exemplars and their
  AUROC (mean and best description, averaged over neurons), \vs the other neurons of the block (Rest).}
  \label{tab:supp-sparse}
  \centering
  \footnotesize
  \setlength{\tabcolsep}{3.5pt}
  \begin{tabular}{@{}ccccccccc@{}}
    \toprule
    & & \multicolumn{2}{c}{distinct exemplars} & \multicolumn{2}{c}{AUROC, mean} & \multicolumn{2}{c}{AUROC, best} \\
    \cmidrule(lr){3-4} \cmidrule(lr){5-6} \cmidrule(l){7-8}
    Block & Floor & Floor & Rest & Floor & Rest & Floor & Rest \\
    \midrule
    3 & 35 & 42 & 69 & 0.645 & 0.746 & 0.872 & 0.931 \\
    6 & 44 & 42 & 68 & 0.607 & 0.778 & 0.868 & 0.926 \\
    9 & 10 & 39 & 80 & 0.780 & 0.833 & 0.985 & 0.983 \\
    11 & 4 & 41 & 76 & 0.867 & 0.888 & 0.948 & 0.983 \\
    \bottomrule
  \end{tabular}
\end{table}

\paragraph{Sparse neurons.}
Each level of the percentile grid covers $10^{-5}$ of the 13.15M probing images, about 130 images.
A neuron that fires on fewer images than the grid spans has most of its levels at its activation
floor, where the images do not drive it. We count a level as at the floor if its activation lies
within 1\% of the neuron's range of grid activations above the lowest level. At blocks 3 and 6, 35
and 44 of the 50 neurons have at least 80\% of their levels at the floor (\cref{tab:supp-sparse}).
Their exemplars repeat more, with a median of 42 distinct exemplars against 68--69 for the other
neurons, and their mean AUROC is 0.10 and 0.17 lower. These neurons are sparse rather than inactive:
they exceed their floor on at most about 2{,}600 ImageNet-21k images, but respond strongly there,
with a median activation at the top level of 0.64 and 1.08, against 0.26 and 0.35 for the other
neurons of their block. The other neurons of blocks 3 and 6 also score
below those of blocks 9 and 11 (mean AUROC 0.75 and 0.78 \vs 0.83 and 0.89). A percentile window
adapted to each neuron's firing rate would give every such neuron exemplars on which it fires (\cref{sec:exp-depth}).

\begin{table}[t]
  \caption{\textbf{Polysemanticity score by layer}, 50 neurons per layer: mean with 95\% bootstrap
  confidence interval. The concept counts $\kappa$ and $\kappa^{+}$ are in \cref{tab:supp-merge-counts}.}
  \label{tab:supp-depth-poly}
  \centering
  \footnotesize
  \begin{tabular}{@{}lc@{}}
    \toprule
    Layer & Polysemanticity score \\
    \midrule
    ResNet18 \texttt{layer1} & 0.610 {\scriptsize[0.585, 0.635]} \\
    ResNet18 \texttt{layer2} & 0.606 {\scriptsize[0.581, 0.629]} \\
    ResNet18 \texttt{layer3} & 0.630 {\scriptsize[0.601, 0.657]} \\
    ResNet18 \texttt{layer4} & 0.633 {\scriptsize[0.610, 0.654]} \\
    \midrule
    ViT-B/16 block 3 & 0.698 {\scriptsize[0.684, 0.711]} \\
    ViT-B/16 block 6 & 0.689 {\scriptsize[0.667, 0.709]} \\
    ViT-B/16 block 9 & 0.663 {\scriptsize[0.637, 0.686]} \\
    ViT-B/16 block 11 & 0.624 {\scriptsize[0.599, 0.647]} \\
    \midrule
    ResNet50-P365 \texttt{layer4} & 0.634 {\scriptsize[0.605, 0.662]} \\
    ViT-B/16 CLS & 0.736 {\scriptsize[0.724, 0.748]} \\
    \bottomrule
  \end{tabular}
\end{table}

\begin{figure*}[t]
  \centering
  \includegraphics[width=\linewidth]{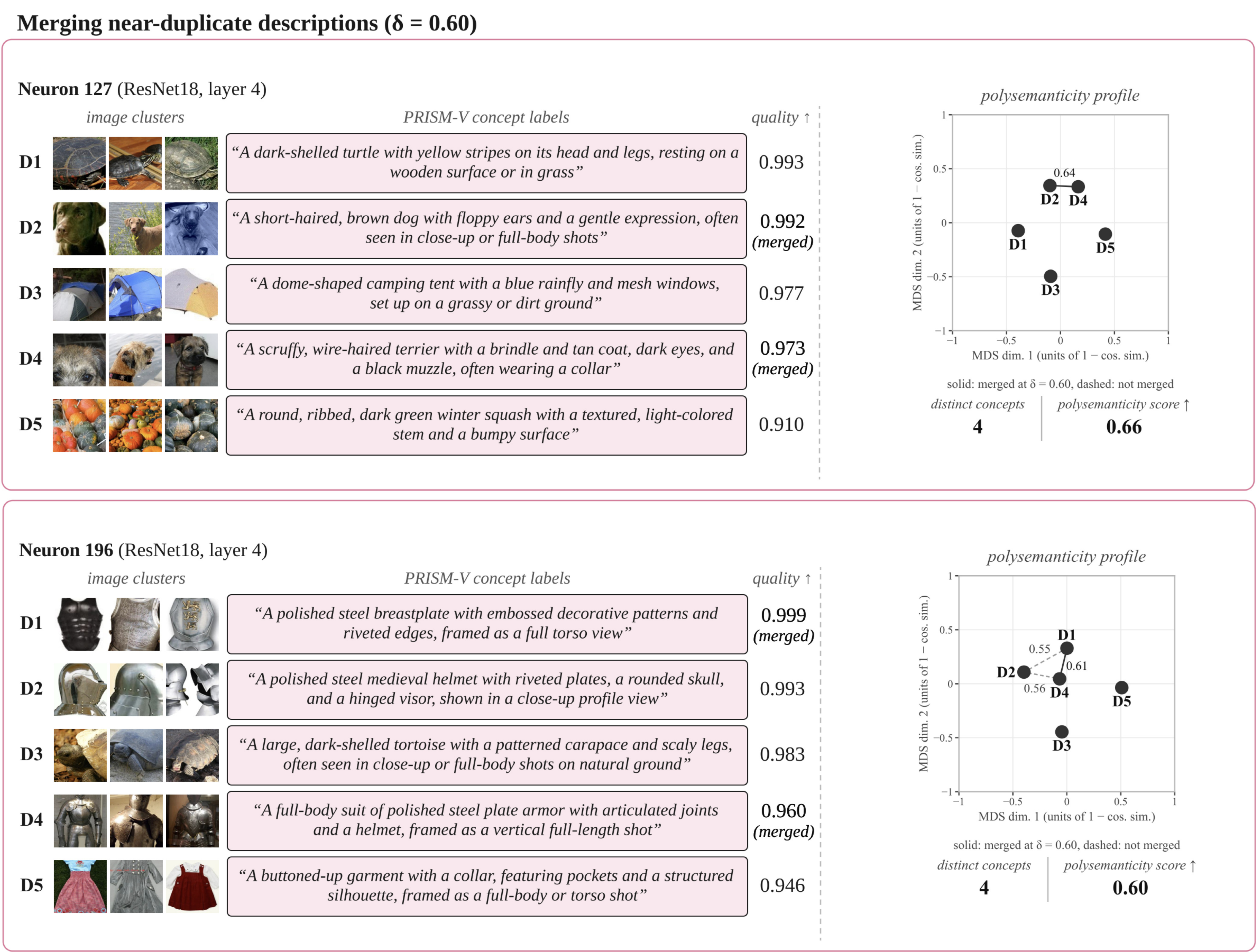}
  \caption{\textbf{Merging near-duplicate descriptions} of two ResNet18 \texttt{layer4} neurons,
  laid out as \cref{fig:qualitative} (top). Merging uses average linkage at $\delta = 0.60$. Lines join
  merged descriptions (solid) and unmerged pairs with a similarity of at least 0.5 (dashed), labeled
  with their cosine similarity. \emph{Top:} neuron 127. The two dog descriptions (D2 and D4, 0.64)
  merge into one concept, so $\kappa^{+} = 4$. \emph{Bottom:} neuron 196. The breastplate (D1) and the
  full suit of armor (D4, 0.61) merge, whereas the helmet (D2), at 0.55 and 0.56 to them, remains a
  separate concept; again $\kappa^{+} = 4$.}
  \label{fig:supp-merge-examples}
\end{figure*}

\begin{table*}[t]
  \caption{\textbf{Linkage and threshold grid.} \emph{Left:} descriptions merged (of 250 per layer)
  on the four benchmark layers, with single / average / complete linkage. \emph{Right:} concept
  counts with average linkage, means over the 500 neurons of the ten evaluated layers, and the
  share of neurons with $\kappa^{+} \geq 4$. The setting used in the paper is in bold.}
  \label{tab:supp-merge-grid}
  \centering
  \footnotesize
  \begin{tabular}{@{}ccccc@{\hspace{14pt}}ccc@{}}
    \toprule
    & \multicolumn{4}{c}{Descriptions merged (single / average / complete)} & \multicolumn{3}{c}{Ten layers, average linkage} \\
    \cmidrule(r{14pt}){2-5} \cmidrule{6-8}
    $\delta$ & ResNet18 \texttt{layer4} & ResNet50-P365 & ViT-B/16 CLS & ResNet18 \texttt{layer1} & $\kappa$ & $\kappa^{+}$ & $\kappa^{+} \geq 4$ \\
    \midrule
    0.50 & 64 / 56 / 50 & 66 / 57 / 53 & 13 / 11 / 11 & 94 / 77 / 73 & 3.98 & 3.47 & 53\% \\
    0.55 & 47 / 39 / 37 & 51 / 41 / 36 & \phantom{0}8 / \phantom{0}8 / \phantom{0}8 & 66 / 58 / 53 & 4.26 & 3.71 & 63\% \\
    \textbf{0.60} & 29 / \textbf{27} / 26 & 36 / \textbf{28} / 25 & \phantom{0}4 / \textbf{\phantom{0}4} / \phantom{0}4 & 50 / \textbf{44} / 40 & \textbf{4.49} & \textbf{3.91} & \textbf{70\%} \\
    0.65 & 19 / 17 / 15 & 20 / 17 / 17 & \phantom{0}1 / \phantom{0}1 / \phantom{0}1 & 36 / 29 / 27 & 4.69 & 4.08 & 75\% \\
    0.70 & 13 / 11 / 11 & 10 / \phantom{0}9 / \phantom{0}9 & \phantom{0}0 / \phantom{0}0 / \phantom{0}0 & 19 / 17 / 17 & 4.83 & 4.20 & 80\% \\
    \bottomrule
  \end{tabular}
\end{table*}

\paragraph{Polysemanticity.}
\Cref{tab:supp-depth-poly} gives the polysemanticity scores plotted in \cref{fig:depth} and those of
the two benchmark layers outside the sweep; \cref{tab:supp-merge-counts} gives the concept counts of
all ten layers. On ResNet50-P365, the scores are close to those of ResNet18
\texttt{layer4} (0.634 \vs 0.633; $\kappa^{+}$ 4.36 \vs 4.42). The ViT-B/16 CLS unit has the highest
polysemanticity score of all layers (0.736) and the largest $\kappa$ (4.92): its descriptions are
the least similar to one another and are almost never merged. After unsupported descriptions are
removed, it keeps 4.20 verified concepts, close to ViT-B/16 block 11 (4.10).

\begin{table*}[t]
  \caption{\textbf{Concept counts by layer} at $\delta = 0.60$, 50 neurons per layer: descriptions
  merged (of 250), mean $\kappa$ and $\kappa^{+}$, the number of neurons with each $\kappa^{+}$, and
  the change in mean AUROC when each merged concept is scored by the mean AUROC of its descriptions.}
  \label{tab:supp-merge-counts}
  \centering
  \footnotesize
  \begin{tabular}{@{}lccccccccccc@{}}
    \toprule
    & & & & \multicolumn{6}{c}{Neurons with $\kappa^{+} =$} & \\
    \cmidrule(lr){5-10}
    Layer & Merged & $\kappa$ & $\kappa^{+}$ & 0 & 1 & 2 & 3 & 4 & 5 & $\Delta$AUROC \\
    \midrule
    ResNet18 \texttt{layer1} & 44 & 4.12 & 3.58 & 0 & 1 & \phantom{0}7 & 14 & 18 & 10 & $+0.005$ \\
    ResNet18 \texttt{layer2} & 40 & 4.20 & 3.54 & 1 & 2 & \phantom{0}4 & 14 & 20 & \phantom{0}9 & $0.000$ \\
    ResNet18 \texttt{layer3} & 33 & 4.34 & 4.00 & 0 & 0 & \phantom{0}6 & \phantom{0}9 & 14 & 21 & $+0.003$ \\
    ResNet18 \texttt{layer4} & 27 & 4.46 & 4.42 & 0 & 0 & \phantom{0}1 & \phantom{0}3 & 20 & 26 & $0.000$ \\
    \midrule
    ViT-B/16 block 3 & 11 & 4.78 & 3.60 & 1 & 3 & \phantom{0}4 & 11 & 19 & 12 & $+0.003$ \\
    ViT-B/16 block 6 & 19 & 4.62 & 3.12 & 1 & 4 & 11 & 14 & 12 & \phantom{0}8 & $-0.005$ \\
    ViT-B/16 block 9 & 19 & 4.62 & 4.14 & 0 & 0 & \phantom{0}4 & \phantom{0}5 & 21 & 20 & $+0.001$ \\
    ViT-B/16 block 11 & 32 & 4.36 & 4.10 & 0 & 2 & \phantom{0}1 & \phantom{0}7 & 20 & 20 & $-0.002$ \\
    \midrule
    ResNet50-P365 \texttt{layer4} & 28 & 4.44 & 4.36 & 0 & 0 & \phantom{0}4 & \phantom{0}5 & 10 & 31 & $-0.001$ \\
    ViT-B/16 CLS & \phantom{0}4 & 4.92 & 4.20 & 0 & 0 & \phantom{0}1 & \phantom{0}8 & 21 & 20 & $-0.001$ \\
    \bottomrule
  \end{tabular}
\end{table*}

\section{Label merging}
\label{sec:supp-merge}

Merging groups a neuron's $k$ descriptions by average-linkage clustering of their cosine similarities
in the OpenCLIP text space, at $\delta = 0.60$ (\cref{sec:method-eval}); the concept count $\kappa$ is
the number of groups, and the verified concept count $\kappa^{+}$ the number after unsupported
descriptions are removed. This section gives the grid of linkages and thresholds behind this
setting, the semantic level at which it merges, and the concept counts of all ten evaluated layers.

\paragraph{Linkage and threshold.}
All three linkages first merge the most similar pair, so they differ only in groups of three or
more descriptions (\cref{tab:supp-merge-grid}). Single linkage merges two groups as soon as one pair
of their descriptions is similar, and so can chain descriptions of related but distinct objects into
one group; complete linkage requires every pair to be similar, and so can split differently worded
descriptions of one kind of object. Average linkage lies between the two. The threshold changes the
counts gradually: from $\delta = 0.50$ to 0.70, the mean $\kappa^{+}$ rises from 3.47 to 4.20, and
94--98\% of the neurons keep at least two verified concepts. The neurons of
\cref{fig:supp-merge-examples} show the effect of the threshold. At $\delta = 0.65$, neither of
their merges occurs, and the two dog breeds (0.64) count as separate concepts; at $\delta = 0.55$,
the helmet also joins the armor descriptions (mean similarity 0.558).

\paragraph{Semantic level of the threshold.}
To characterize the level at which $\delta = 0.60$ merges, we inspected the merged groups of the
four benchmark layers. Most merges join descriptions of the same kind of object, or of the same
pattern for textures, from near-identical wording (similarity up to 0.93) to differently worded
descriptions of one kind of animal, such as the two dog breeds of \cref{fig:supp-merge-examples}
(0.64). Others join related kinds within a category, such as different animals in the same setting,
while less similar objects stay apart: the breastplate merges with the full suit of armor (0.61),
whereas the helmet (0.55 and 0.56) remains a concept of its own. The counts $\kappa$ and
$\kappa^{+}$ thus count concepts mostly at the level of object kinds rather than of individual
wordings. Where merging joins distinct concepts, the counts err toward fewer concepts, and since
merging follows scoring, $\delta$ can be set to the level an application needs without rerunning the pipeline
(\cref{tab:supp-merge-grid}).

\paragraph{Concept counts by layer.}
\Cref{tab:supp-merge-counts} gives the counts behind \cref{sec:exp-concepts}. Merging removes the
most descriptions on ResNet18 \texttt{layer1} (44 of 250) and the fewest on the ViT-B/16 CLS unit
(4). $\kappa^{+}$ is lowest on ViT-B/16 blocks 3 and 6, which have the most unsupported descriptions
(\cref{sec:supp-depth}). Of the 500 neurons, 3 have no verified concept and 12 have one; only two,
among them ViT-B/16 block-11 neuron 1408 (\cref{sec:exp-concepts}), have a single concept already
before unsupported descriptions are removed ($\kappa = 1$).

\begin{figure*}[t]
  \centering
  \small
  \fbox{\begin{minipage}{0.97\linewidth}
  \textbf{System prompt (both variants).} You are an expert visual concept analyst.

  \medskip
  \textbf{Descriptive prompt (\method).} You are shown \{n\} images that were grouped together by an
  automatic system because they share a common visual concept or pattern.

  Identify the most specific concept that is present in as many of these images as possible, and
  describe ONE prototypical example of it concretely --- name colors, materials, textures, shapes, or
  characteristic poses that are visibly shared. If no single concept covers every image, choose the one
  shown in the greatest number of images rather than describing any single image. Frame the description
  around a single subject in the singular form (for example ``a dark-glass wine bottle with a printed
  label'' rather than ``bottles of wine with labels''), so that a reader or a text-to-image model would
  picture one canonical instance rather than a group or grid. Also state how the subject is framed if
  the images agree on it --- for example a tightly cropped close-up filling the frame, a full object
  seen at a distance, or a subject within a wider scene --- so the described viewpoint matches the
  images. Avoid generic filler that adds words without detail (for example ``unified by their X form'',
  ``with varied X'', or ``in various settings''). Respond with one noun phrase of roughly 10 to 25
  words. Do not give multiple alternatives, explanations, or trailing punctuation.

  Concept:

  \medskip
  \textbf{Concise prompt (ablation).} You are shown \{n\} images that were grouped together by an
  automatic system because they share a common visual concept or pattern.

  Identify the single most specific concept that unites ALL of these images. Respond with a concise
  noun phrase of AT MOST 5 words. Do not include explanations, alternative answers, or trailing
  punctuation.

  Concept:
  \end{minipage}}
  \caption{\textbf{Labeling prompts.} \{n\} is the number of images shown, 8 or all images of a
  smaller cluster. The concise prompt is decoded with at most 32 new tokens and truncated at 5 words;
  the descriptive prompt with at most 160 tokens and 30 words (\cref{sec:supp-impl}).}
  \label{fig:supp-prompts}
\end{figure*}
\section{Extended ablations}
\label{sec:supp-ablations}

\Cref{tab:supp-ablations} gives the ablations of \cref{tab:ablations} in full, as paired differences
to \method on the 50 ResNet18 \texttt{layer4} benchmark neurons, together with $\kappa$, the number of
merged descriptions and the description length. Significance refers to the Holm-corrected Wilcoxon
test throughout; a few small differences have bootstrap intervals that exclude zero without reaching
significance. GMP differs significantly only in the mean MAD ($-$0.57). Exact top-100 sampling raises all four
quality scores and lowers $\kappa$ and $\kappa^{+}$ by 0.34 and 0.32 (Holm-corrected $p = 0.09$; both
bootstrap intervals exclude zero): it concentrates on the neuron's dominant concept
(\cref{sec:exp-design}) and merges 44 instead of 27 descriptions. The OpenCLIP encoder, whose image
clusters share the text space in which polysemanticity is measured, raises all three
polysemanticity measures, and none of its quality differences is significant. The concise prompt lowers all
four quality scores, yet its best description still exceeds each of the five baselines on this layer
in AUROC and MAD (Holm-corrected over these ten tests, $p \leq 0.03$). Its polysemanticity is not
comparable: descriptions of 2.8 words embed closer
together than those of 17.9 words (mean pairwise cosine similarity 0.53 \vs 0.37), so 79 of its 250
descriptions merge at $\delta = 0.60$, against 27.

\begin{table*}[t]
  \caption{\textbf{Design-choice ablations in full} (\cref{tab:ablations}), 50 ResNet18
  \texttt{layer4} neurons. First row: means of \method; other rows: paired mean differences to
  \method with 95\% bootstrap confidence intervals. Bold: paired Wilcoxon test, Holm-corrected
  $p < 0.05$ (within each variant, over the four quality scores and over the three polysemanticity
  measures). Merged: descriptions merged (of 250); words: mean words per description. The
  polysemanticity of the concise descriptions is not comparable.}
  \label{tab:supp-ablations}
  \centering
  \footnotesize
  \setlength{\tabcolsep}{3.0pt}
  \begin{tabular}{@{}lccccccccc@{}}
    \toprule
    & \multicolumn{2}{c}{AUROC} & \multicolumn{2}{c}{MAD} & & & & & \\
    \cmidrule(lr){2-3} \cmidrule(lr){4-5}
    Variant & best & mean & best & mean & PS & $\kappa$ & $\kappa^{+}$ & Merged & Words \\
    \midrule
    \method & 0.994 & 0.954 & 5.73 & 3.99 & 0.633 & 4.46 & 4.42 & 27 & 17.9 \\
    \midrule
    GMP & $-$0.002 & $-$0.016 & $-$0.26 & \textbf{$-$0.57} & +0.011 & +0.06 & +0.04 & 24 & 17.8 \\
      & {\scriptsize[$-$0.004, +0.001]} & {\scriptsize[$-$0.032, $-$0.0004]} & {\scriptsize[$-$0.68, +0.18]} & {\scriptsize[$-$0.85, $-$0.29]} & {\scriptsize[$-$0.014, +0.036]} & {\scriptsize[$-$0.16, +0.30]} & {\scriptsize[$-$0.20, +0.28]} & & \\
    Exact top-100 & \textbf{+0.002} & \textbf{+0.013} & \textbf{+1.14} & \textbf{+0.79} & $-$0.023 & $-$0.34 & $-$0.32 & 44 & 18.1 \\
      & {\scriptsize[+0.001, +0.004]} & {\scriptsize[+0.002, +0.025]} & {\scriptsize[+0.80, +1.49]} & {\scriptsize[+0.54, +1.04]} & {\scriptsize[$-$0.049, +0.001]} & {\scriptsize[$-$0.64, $-$0.04]} & {\scriptsize[$-$0.64, $-$0.02]} & & \\
    OpenCLIP & $-$0.002 & $-$0.014 & +0.06 & $-$0.17 & \textbf{+0.025} & \textbf{+0.26} & \textbf{+0.22} & 14 & 18.0 \\
      & {\scriptsize[$-$0.0042, $-$0.0001]} & {\scriptsize[$-$0.029, +0.001]} & {\scriptsize[$-$0.24, +0.38]} & {\scriptsize[$-$0.33, $-$0.01]} & {\scriptsize[+0.011, +0.039]} & {\scriptsize[+0.10, +0.42]} & {\scriptsize[+0.04, +0.42]} & & \\
    Concise prompt & \textbf{$-$0.010} & \textbf{$-$0.058} & \textbf{$-$0.58} & \textbf{$-$0.76} & -- & -- & -- & 79 & 2.8 \\
      & {\scriptsize[$-$0.022, $-$0.002]} & {\scriptsize[$-$0.078, $-$0.038]} & {\scriptsize[$-$0.92, $-$0.24]} & {\scriptsize[$-$1.00, $-$0.51]} & & & & & \\
    \bottomrule
  \end{tabular}
\end{table*}

\paragraph{Exact top-100 \vs percentile sampling.}
Exact top-100 sampling keeps the 100 images that activate a neuron most among the 13.15M probing
images, whereas the percentile grid keeps one image per level across the top 0.1\% of activations
(\cref{sec:method-sampling}). The top-100 images often repeat: per neuron, they contain 75 distinct
photos on average, the others being copies or re-crops of one photo (DINOv2 cosine similarity above
0.9), against 87 of the 89 percentile exemplars. Over the 50 benchmark neurons, the percentile grid
finds more verified concepts for 17 neurons and fewer for 10. \Cref{fig:supp-sampling-127,%
fig:supp-sampling-459,fig:supp-sampling-429} show the exemplar sets of three neurons. For neuron 127,
all five top-100 clusters show dogs, one of them copies of a single puppy photo; the percentile grid
keeps the dogs in two clusters and adds turtles, tents and squash ($\kappa^{+}$ 4 \vs 3). For neuron
459, four top-100 clusters show elephants and merge into one concept, and the fifth shows trilobite
fossils; the percentile grid covers the elephants in two clusters and adds radially ribbed patterns,
such as mushroom gills and sand dunes, finely striped textures and warthogs ($\kappa^{+}$ 4 \vs 2).
For neuron 429, both sets show watches, clocks and labeled bottles, which top-100 sampling splits
into five clusters; only the percentile grid also reaches a different concept, spaniel portraits, at
an AUROC of 0.91.

\begin{figure}[t]
  \centering
  \includegraphics[width=\linewidth]{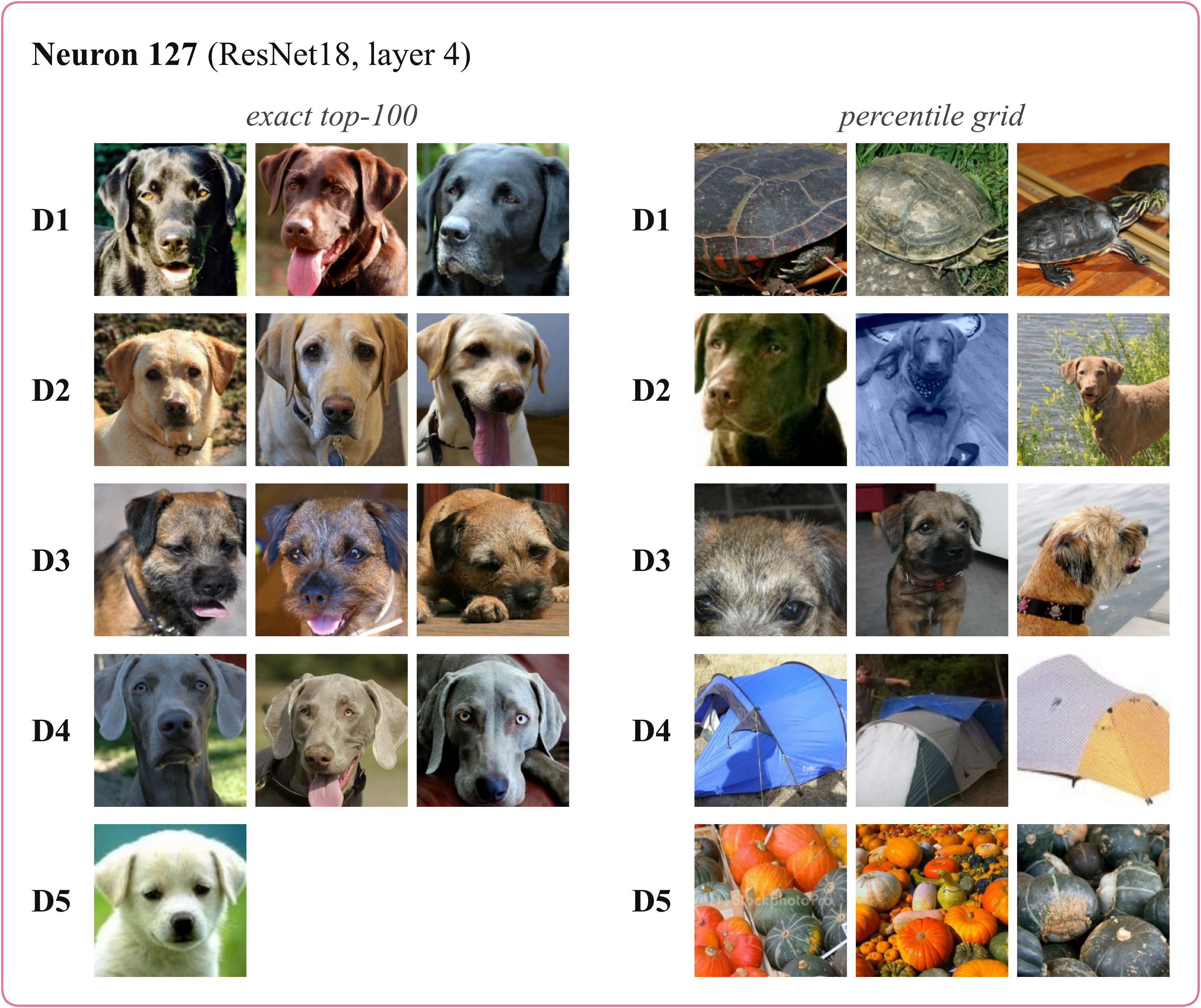}
  \caption{\textbf{Exemplar sets of ResNet18 \texttt{layer4} neuron 127} with exact top-100 sampling
  (left) and the percentile grid (right), both with GAP. Each row shows the three exemplars closest to
  the centroid of one concept cluster; rows are grouped by merged concept and ordered by the AUROC of
  their descriptions. Copies of an exemplar already shown are skipped, so a cluster of copies shows a
  single image.}
  \label{fig:supp-sampling-127}
\end{figure}

\begin{figure}[t]
  \centering
  \includegraphics[width=\linewidth]{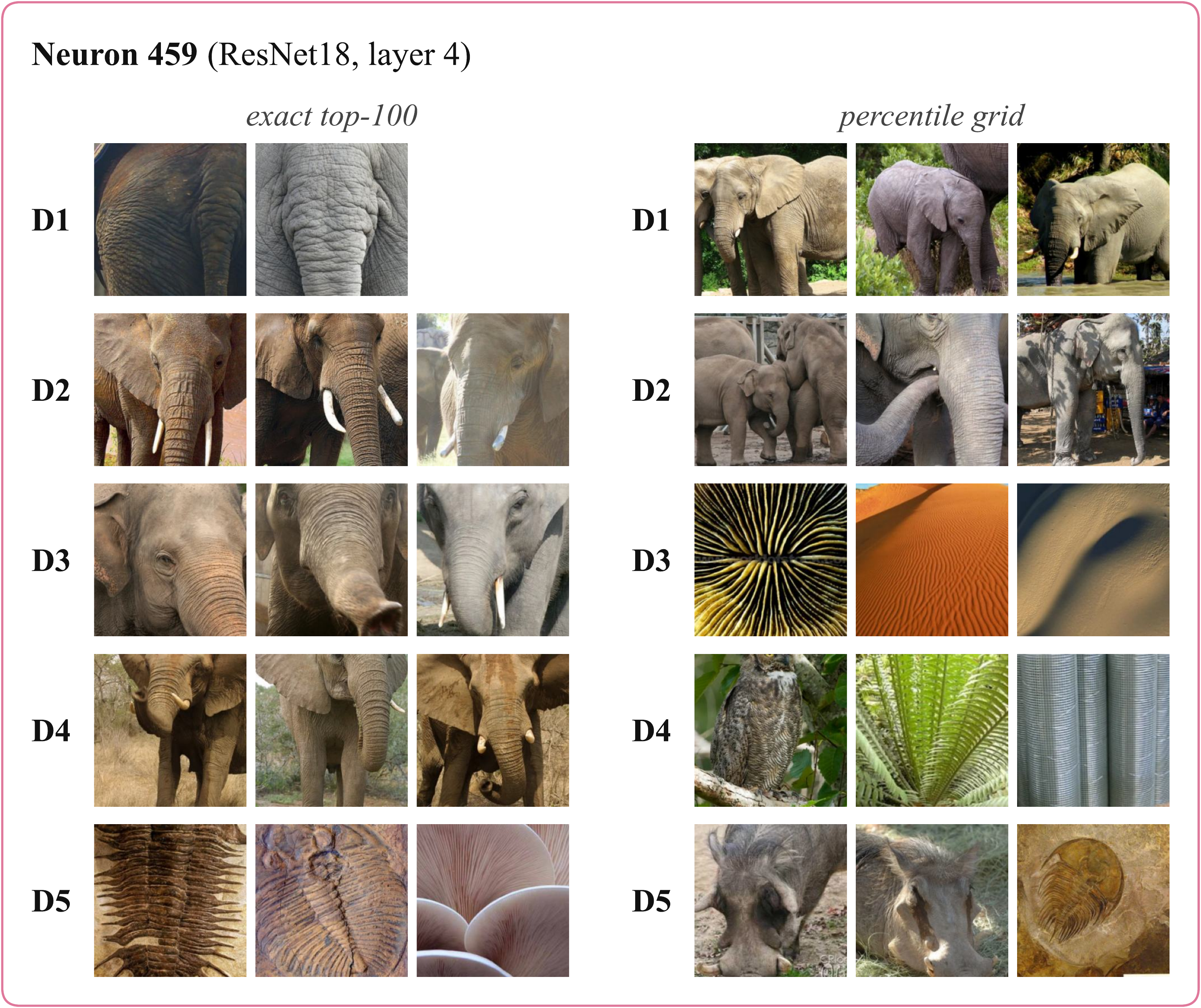}
  \caption{\textbf{Exemplar sets of neuron 459}, as in \cref{fig:supp-sampling-127}.}
  \label{fig:supp-sampling-459}
\end{figure}

\begin{figure}[t]
  \centering
  \includegraphics[width=\linewidth]{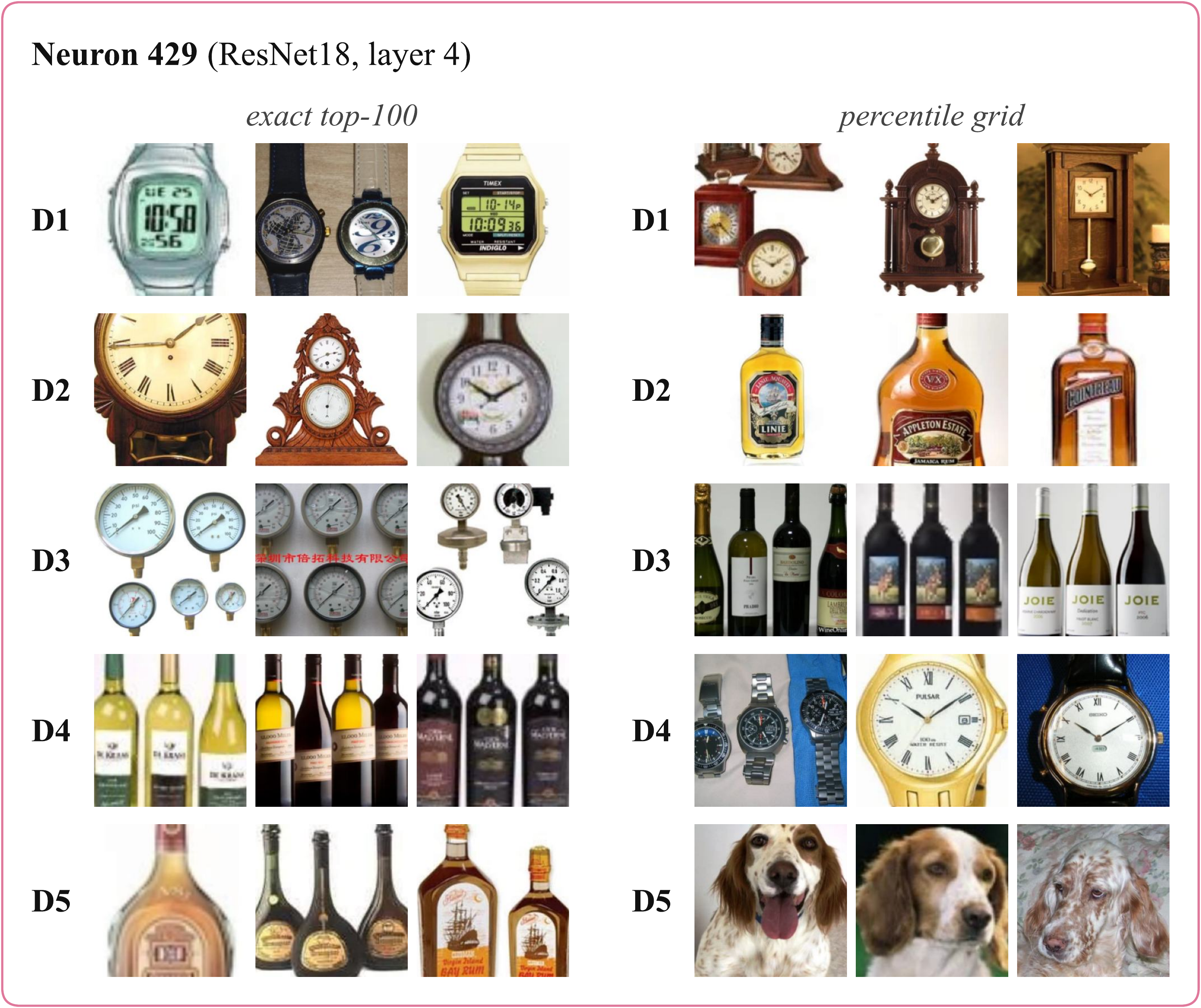}
  \caption{\textbf{Exemplar sets of neuron 429}, as in \cref{fig:supp-sampling-127}.}
  \label{fig:supp-sampling-429}
\end{figure}

\paragraph{Clustering encoder.}
In an earlier protocol of the depth sweep (GMP, an earlier version of the descriptive prompt, 500
control images, 20 to 60 neurons per layer), DINOv2 gave a higher mean AUROC than OpenCLIP at 8 of 9
layers of ResNet18 and ViT-B/16. Replacing DINOv2 with DINOv3 in that protocol, on 60 ResNet18
\texttt{layer4} and 20 ViT-B/16 block-11 neurons, changed the best AUROC by $-0.004$ [$-0.012$, 0.003],
the mean AUROC by $-0.001$ [$-0.013$, 0.011], the MAD of the best description by $-0.15$ [$-0.44$,
0.14] and the mean MAD by $-0.07$ [$-0.21$, 0.09] (paired differences with 95\% bootstrap confidence
intervals); all four intervals include zero.

\paragraph{Labeling prompts.}
\Cref{fig:supp-prompts} gives both prompts. They label the same clusters from the same exemplars, so
their descriptions pair one to one: the concise description scores lower for 185 of the 250 clusters
and higher for 65, by more than 0.2 AUROC for 27 and 3 of them. The large drops follow the two
patterns of \cref{sec:exp-design}: the short description keeps the object but drops the attribute that
drives the neuron, or names a broader category that the synthesized images no longer match.

\begin{table}[t]
  \caption{\textbf{Concept sets of joint sampling} for ResNet18 \texttt{layer4} neuron 182
  (\cref{fig:circuits}): one partner per concept, specific to it except for the airliner, which
  receives its top-ranked neuron, a partner shared by several concepts and an unrelated control.
  Joint set: the five clusters of the images that activate both neurons, summarized from their
  descriptions.}
  \label{tab:supp-joint-sets}
  \centering
  \footnotesize
  \setlength{\tabcolsep}{3pt}
  \begin{tabular}{@{}rlp{5.05cm}@{}}
    \toprule
    Partner & Role & Joint set \\
    \midrule
    207 & sailboat      & sailboat, sailboat, building with window grid, ship mast with rigging, sailboat \\
    65  & lattice tower & lattice ride structure, transmission tower, truss bridge, ship mast with rigging, lattice observation tower \\
    229 & hawk          & vulture, perched raptor, bird in flight, raptor head, soaring hawk \\
    173 & shorebird     & sailing dinghy, swan, coast guard vessel, penguin colony, soaring hawk \\
    59  & airliner      & airliner on tarmac, wading bird, gull, swan, farmstead \\
    26  & shared        & perched bird of prey, tall ship, lattice tower, wading bird, transmission tower \\
    160 & control       & tree, perched bird of prey, wading bird, white tent, lion \\
    \bottomrule
  \end{tabular}
\end{table}

\begin{figure}[t]
  \centering
  \includegraphics[width=\linewidth]{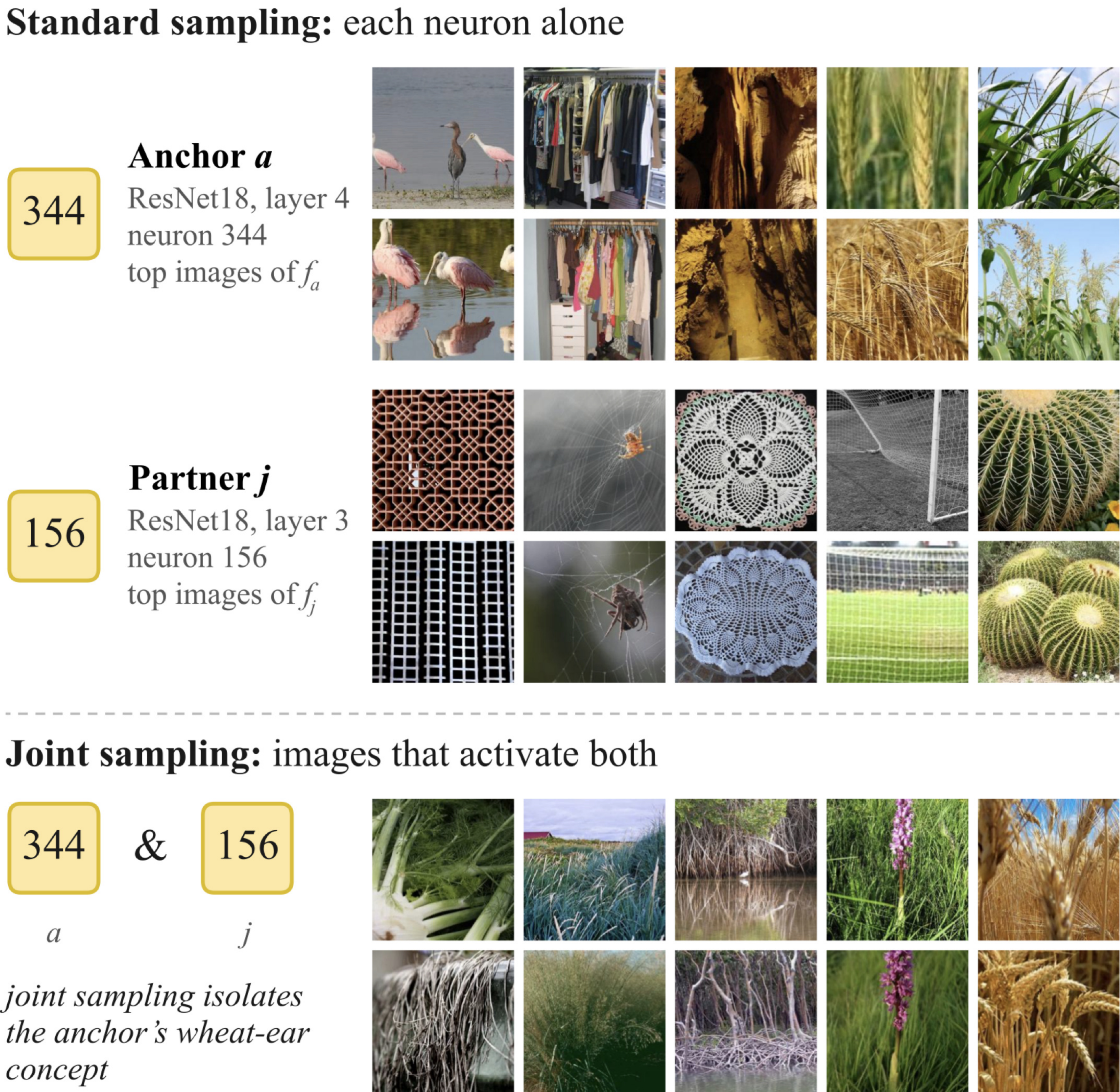}
  \caption{\textbf{Joint sampling, ResNet18 \texttt{layer4} neuron 344} and \texttt{layer3} neuron
  156, laid out as \cref{fig:circuits} with all five concepts of each sampling (two exemplars per
  concept cluster, chosen close to its centroid). Alone, the partner responds to fine, thin, repeated
  strands: wire mesh, spider webs, crocheted lace, nets and cactus spines. Images that activate both
  show plant structures, such as feathery grasses and orchid spikes, and golden wheat ears, isolating
  the anchor's wheat-ear concept.}
  \label{fig:supp-joint-344}
\end{figure}

\begin{figure}[t]
  \centering
  \includegraphics[width=\linewidth]{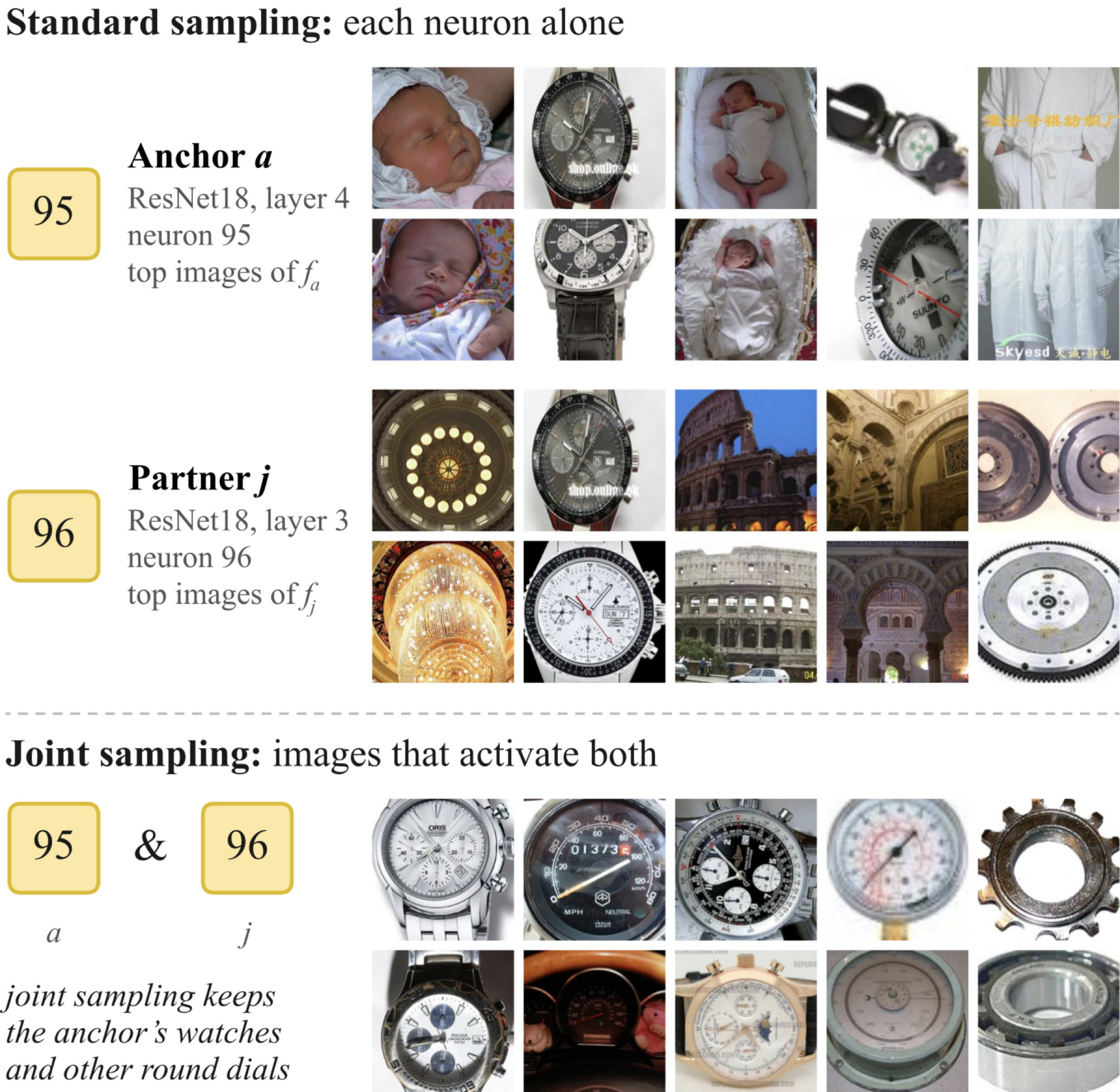}
  \caption{\textbf{Joint sampling, ResNet18 \texttt{layer4} neuron 95} and \texttt{layer3} neuron
  96, laid out as \cref{fig:supp-joint-344}. Alone, the partner responds to round, radially
  structured objects: domes, amphitheater tiers, arches, flywheels and chronograph watches. Images
  that activate both show watches, a speedometer, gauges and a ring gear: joint sampling keeps the
  anchor's watch concept together with other round dials.}
  \label{fig:supp-joint-95}
\end{figure}

\section{Cross-layer analysis: concept sets and further anchors}
\label{sec:supp-circuits}

This section details the analysis of \cref{sec:circuits}, gives the concept sets of neuron 182 and
shows two further anchors. All anchors are ResNet18 \texttt{layer4} neurons with $k = 5$ concepts
from the benchmark pipeline, the upstream neurons are the 256 neurons of \texttt{layer3}, and every
feature uses GAP.

\paragraph{Co-activation.}
For each concept, AUROC and MAD compare an upstream neuron's feature on all exemplars of the concept
cluster with its feature on the 500 class-balanced ImageNet validation images, and the top-25 set
holds the 10\% of the upstream neurons ranked highest by AUROC\,$\times$\,MAD. Before scoring, we
check that the exemplar crops reproduce the anchor activations recorded during sampling. As for
neuron 182 (\cref{sec:circuits}), concepts that look alike share more of their top-25 neurons. For
neuron 95 (\cref{fig:supp-joint-95}), the two baby concepts share 12 and the wristwatch and the
compass share 16, whereas a baby concept and a dial share at most 2.

\begin{figure*}[t]
  \centering
  \includegraphics[width=\linewidth]{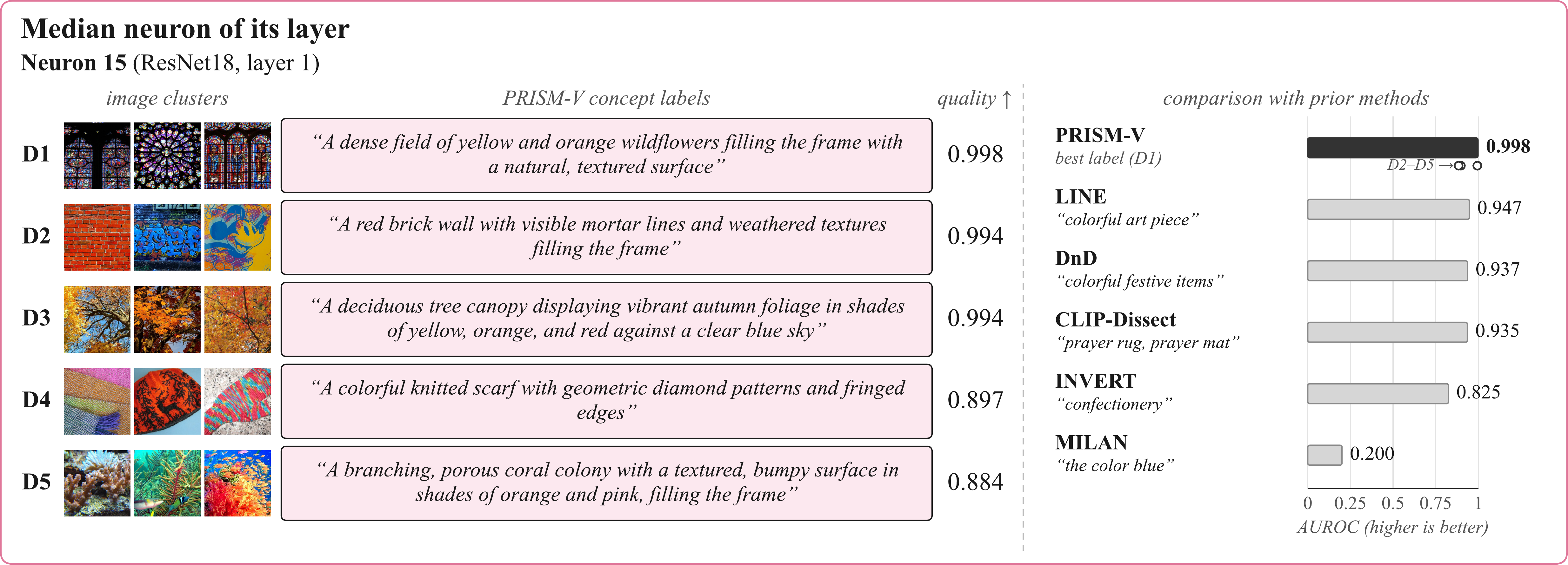}\par\vspace{4pt}
  \includegraphics[width=\linewidth]{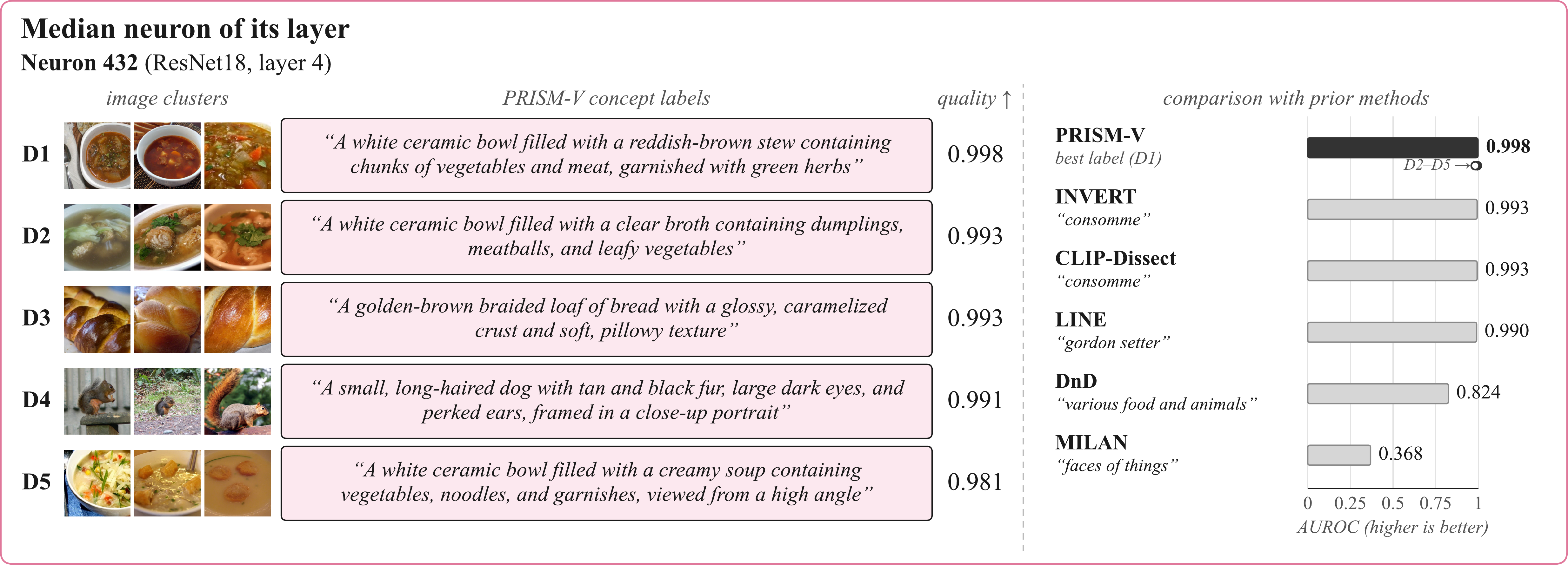}
  \caption{\textbf{Median neurons of ResNet18 \texttt{layer1} and \texttt{layer4}}, laid out as
  \cref{fig:qualitative} (bottom): per layer, the median of the 50 random benchmark neurons by the AUROC of its best
  description (rank 25). Each row shows three images of a concept cluster, closest to its centroid, its
  description and its quality (AUROC); \emph{right:} the best description of \method (circles:
  D2--D5) compared to the single labels of the five baselines.}
  \label{fig:supp-median-r18}
\end{figure*}

\paragraph{Joint score.}
The empirical CDFs $\hat{F}$ of \cref{eq:joint} use a fixed sample of 50k ImageNet-21k images,
drawn with its own seed, and both neurons of a pair are ranked against the same sample. A plain rank
would place about 263 of the 13.15M streamed images between two consecutive reference values, so
$\hat{F}$ interpolates linearly between them, and above the reference maximum it orders images by
how many reference standard deviations their feature exceeds it. All pairs of an anchor are sampled
in one pass over ImageNet-21k with the percentile grid of \cref{eq:sampling}, and their exemplars are
clustered and described unchanged. On every clustered exemplar of the pairs shown here, both neurons
exceed the 97th percentile of the reference (the 95th for the control), so no joint set stems from
images on which one of the two neurons is weak.

\paragraph{Partners.}
Per concept, we prefer a specific partner, which ranks among the top three for that concept (ranks
four and five if none qualifies) and outside the top five of every other concept; otherwise, the
concept receives its top-ranked neuron. An anchor also receives partners shared by several concepts
and an unrelated control, a neuron with a weak response that is in no concept's top-25 set.

\paragraph{Neuron 182.}
\Cref{tab:supp-joint-sets} lists the concept sets of all partners. For the sailboat, the lattice
tower and the hawk, the joint set centers on the concept: four of its five clusters show sailboats
or ship rigging, all five show lattice, truss or rigging structures (\cref{fig:circuits}), and all
five show birds, mostly birds of prey. The shorebird partner combines water birds with boats. The
airliner shares its upstream neurons with the two birds, and the joint set of its top-ranked neuron
mixes an airliner with a wading bird, a gull and a swan. The shared partner spans raptors, lattice
towers and a tall ship, and the control partner yields mostly unrelated scenes.

\paragraph{Neurons 344 and 95.}
For neuron 344, the wheat-ear partner ranks fourth for that concept and at best 38th for the others.
Alone, it responds to thin, repeated strands without showing wheat; joint sampling keeps plant
structures and wheat ears (\cref{fig:supp-joint-344}). For neuron 95, the wristwatch partner ranks
second for that concept and seventh for the compass, the other dial. Alone, it shows
watches in one cluster (9 of 99 exemplars); in the joint set, watches make up 35 of the 76 exemplars, and together with a speedometer
and gauges most show round dials, though none a compass (\cref{fig:supp-joint-95}).

\begin{figure*}[t]
  \centering
  \includegraphics[width=\linewidth]{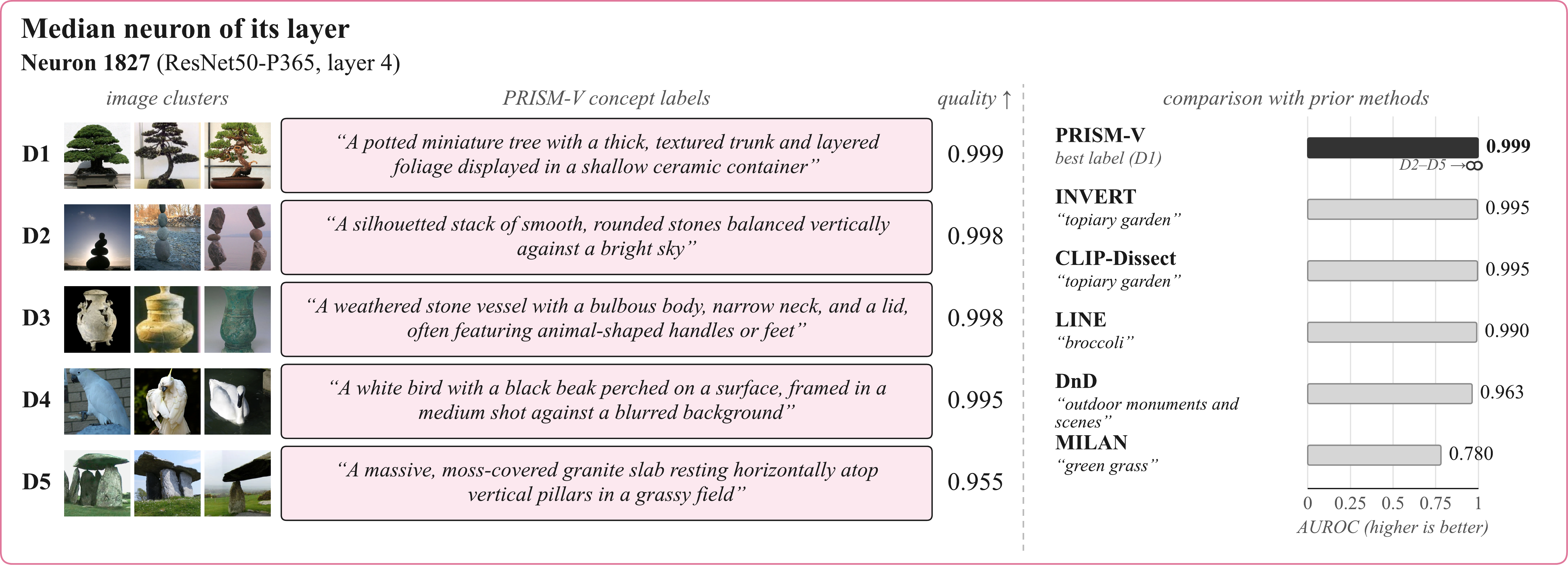}\par\vspace{4pt}
  \includegraphics[width=\linewidth]{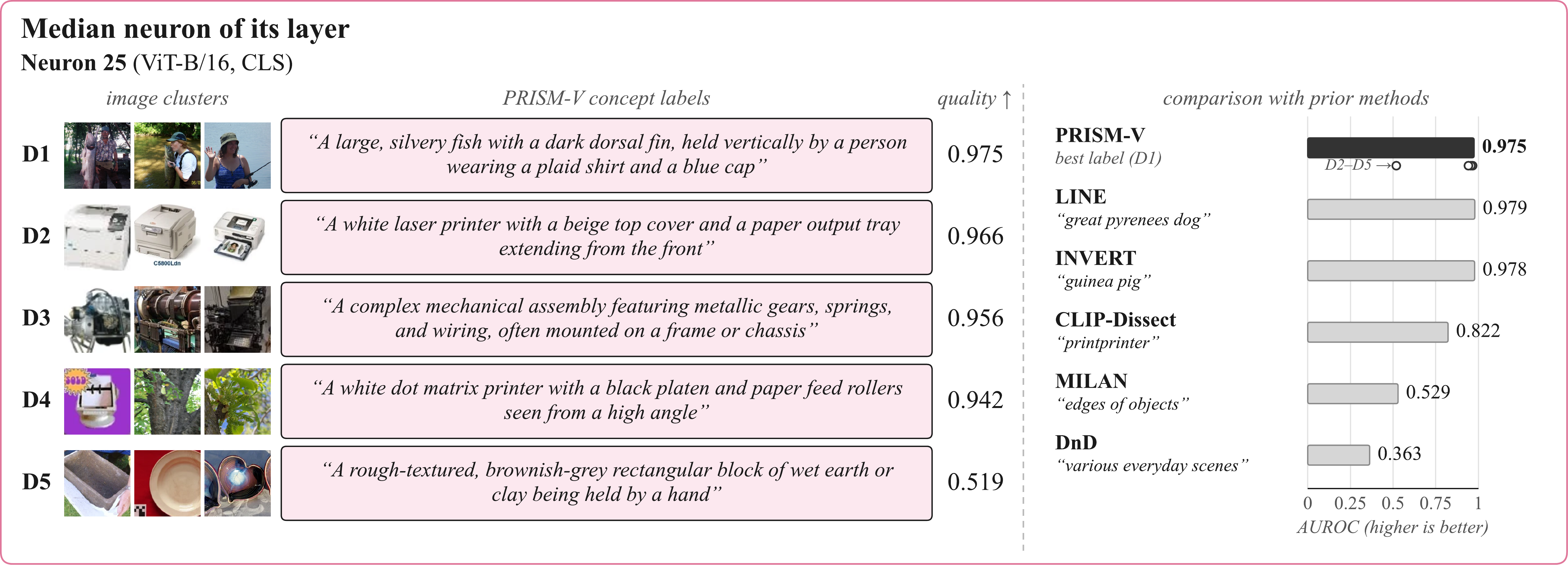}
  \caption{\textbf{Median neurons of ResNet50-P365 \texttt{layer4} and the ViT-B/16 CLS unit}, selected
  and laid out as in \cref{fig:supp-median-r18}.}
  \label{fig:supp-median-r50-vit}
\end{figure*}

\section{Additional qualitative examples}
\label{sec:supp-qualitative}
\makeatletter\setlength{\@dblfptop}{0pt}\makeatother %

To show neurons that are typical rather than selected, \cref{fig:supp-median-r18,fig:supp-median-r50-vit}
give, for each of the four benchmark layers, the median of its 50 randomly sampled neurons: the neuron
ranked 25th by the AUROC of its best description (the upper of the two middle neurons). Their best descriptions score 0.975 to 0.999, above all
five baselines for three of the four neurons and within 0.004 of the best baseline for the CLS unit.
Each of the four neurons has several supported concepts that a single label does not cover:
ResNet18 \texttt{layer4} neuron 432 responds to a stew, two soups, a braided loaf and a small dog
(0.98--1.00), where the baselines name one of them, such as ``consomme'' or ``gordon setter'';
ResNet50-P365 neuron 1827 responds to a bonsai, balanced stones, a stone vessel, a white bird and a
stone slab on pillars (0.96--1.00), labeled ``topiary garden'' by two baselines. At \texttt{layer1},
the concepts of neuron 15 are dense, colorful textures, such as wildflower fields, brick walls and
autumn foliage. A cluster can combine images that share such a texture, and its description then
follows part of them: the first cluster of neuron 15 holds stained-glass windows and wildflower
fields, and its description of the wildflowers scores 0.998. As for \texttt{layer1} neuron 20
(\cref{sec:exp-qualitative}), the weakest description of the CLS unit scores just above 0.5 (0.52).

\begin{figure*}[t]
  \centering
  \includegraphics[width=\linewidth]{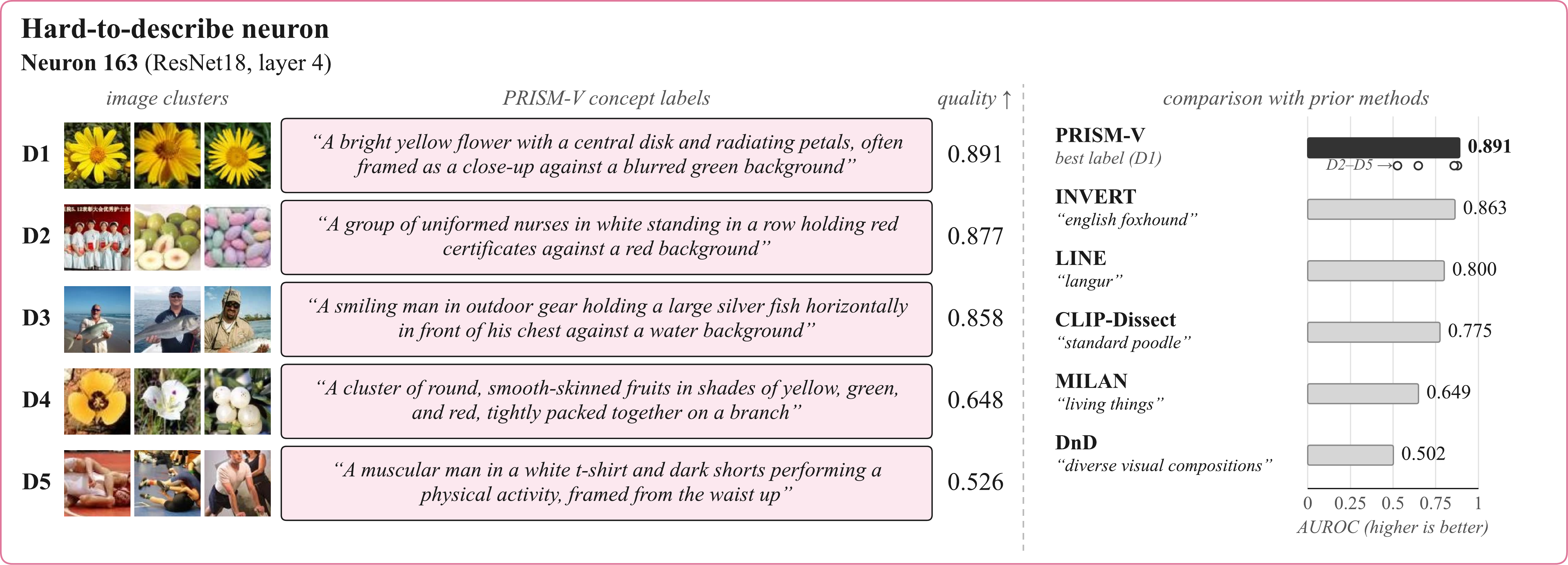}\par\vspace{4pt}
  \includegraphics[width=\linewidth]{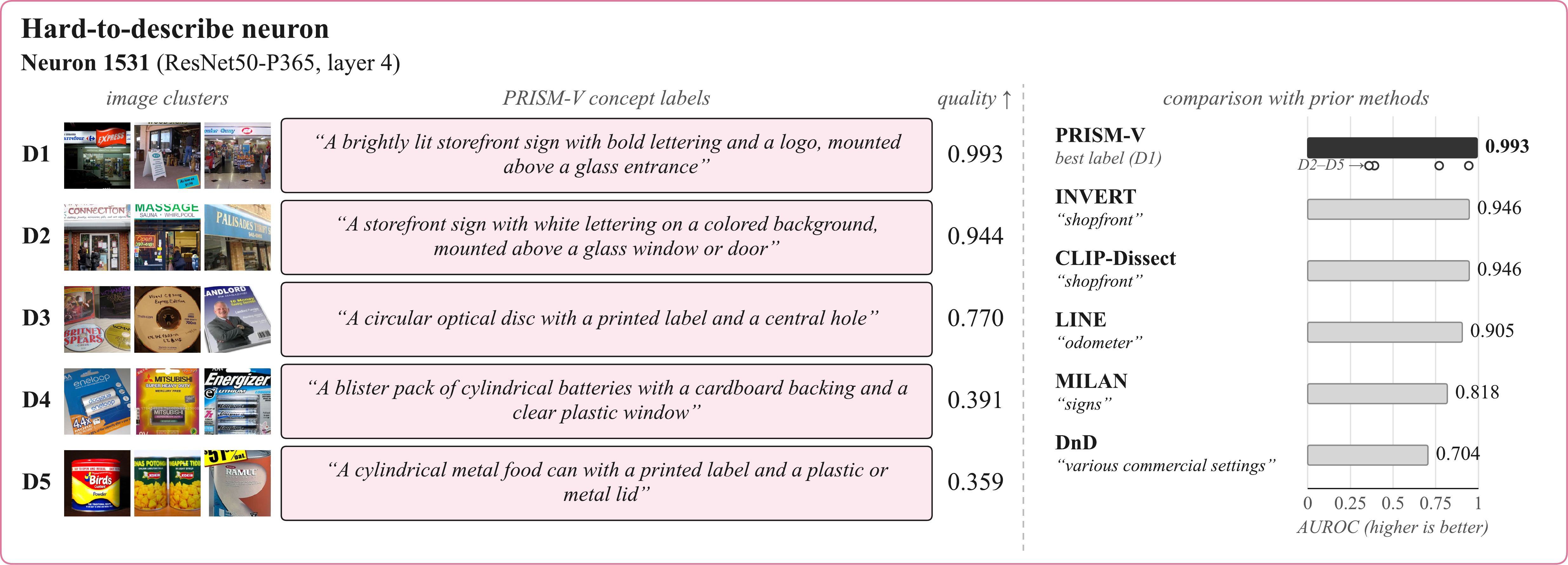}
  \caption{\textbf{Hard-to-describe neurons} of \cref{sec:exp-qualitative}, laid out as
  \cref{fig:supp-median-r18}: ResNet18 \texttt{layer4} neuron 163, second lowest of its layer by mean
  AUROC, and ResNet50-P365 neuron 1531, lowest of its layer.}
  \label{fig:supp-hard}
\end{figure*}

\subsection{Hard-to-describe neurons}
\label{sec:supp-hard}

\Cref{fig:supp-hard} shows the two neurons of \cref{sec:exp-qualitative}. The exemplars of ResNet18
\texttt{layer4} neuron 163 are blurry, low-resolution photographs of varied content. Its
descriptions name the depicted content, and whether they also capture the blur depends on the
cluster: the best description asks for a yellow flower against a blurred green background, its
synthesized images show a sharp flower in front of such a background, and it scores 0.891, above all
five baselines, none of whose labels refers to the image quality. Because the shared property is the
image quality rather than the content, its clusters can mix content, and the two clusters with the
most mixed content score lowest (0.65 and 0.53). The exemplars of ResNet50-P365 neuron 1531 all show
printed lettering. The two storefront
descriptions center on the lettering and score 0.993 and 0.944, the first above all baseline
labels, such as ``shopfront'' (0.946) and ``signs'' (0.818). The three other clusters show lettering
on optical discs, battery packs and food cans; their descriptions center on the object that carries
it and score 0.36 to 0.77, which places the neuron last of its layer by mean AUROC.

\end{document}